\documentclass{article}
\usepackage{microtype}
\usepackage{graphicx}
\usepackage{booktabs}
\makeatletter
\let\rowfile\@@input
\makeatother
\usepackage[hyperfootnotes=false]{hyperref}

\ifdefined\ICMLreview
  \usepackage{icml2027}
\else
  \usepackage[preprint]{icml2027}
  \makeatletter
  \renewcommand{\ICML@preprint}{\textit{Preprint.}}
  \makeatother
  \hypersetup{pdfsubject={Preprint}}
\fi
\usepackage{bookmark}
\usepackage{needspace}
\makeatletter
\newcommand{\outlineentry}[2]{\bookmark[level=#1,dest=\@currentHref]{#2}}
\makeatother
\usepackage{amsmath,amssymb,mathtools,amsthm}
\newtheorem{theorem}{Theorem}
\newtheorem{lemma}[theorem]{Lemma}
\newtheorem{proposition}[theorem]{Proposition}
\newcommand{\E}{\mathbb E}
\newcommand{\ind}{\mathbf 1}
\newcommand{\loss}{\mathcal L}
\icmltitlerunning{Re-optimizing Model Escalation after Conformal Calibration}
\definecolor{sea}{RGB}{0,102,99}
\newcommand{\ours}[1]{{\color{sea}\textbf{#1}}}
\newcommand{\kr}{k_\lambda}
\newcommand{\Sc}{\mathcal S}
\newcommand{\Rc}{\mathcal R}
\newcommand{\FullSet}{\mathcal I^{+}}
\newcommand{\uhat}{\widehat U}
\begin{document}
\twocolumn[
\icmltitle{How Many Answers Should We Retry:\texorpdfstring{\\}{ }
The Limits of Re-optimization after Conformal Calibration}
\icmlsetsymbol{corresponding}{*}
\begin{icmlauthorlist}
  \icmlauthor{Beining Xu}{smbu}
  \icmlauthor{Qiang Ma}{hku}
  \icmlauthor{Jiahao Yuan}{ECNU}
  \icmlauthor{Sichen Wang}{smbu}
  \icmlauthor{Chengxi Kuang}{smbu}
  \icmlauthor{Yixin Yang}{smbu}

  \icmlauthor{Zhiyuan Wang}{cityu,corresponding}
  \icmlauthor{Kaidi Xu}{cityu,HKUN,corresponding}
\end{icmlauthorlist}
\icmlaffiliation{smbu}{Shenzhen MSU-BIT University}
\icmlaffiliation{cityu}{City University of Hong Kong}
\icmlaffiliation{HKUN}{Hong Kong Institute of AI for Science}
\icmlaffiliation{hku}{The University of Hong Kong}
\icmlaffiliation{ECNU}{East China Normal University}
\icmlcorrespondingauthor{Zhiyuan Wang}{yhzywang@gmail.com}
\icmlcorrespondingauthor{Kaidi Xu}{kaidixu@cityu.edu.hk}
\icmlkeywords{conformal risk control, model escalation, batch routing, simultaneous inference}
\vskip 0.3in
]
\printAffiliationsAndNotice{\enspace}

\begin{figure*}[t]
\centering
\includegraphics[width=.95\linewidth]{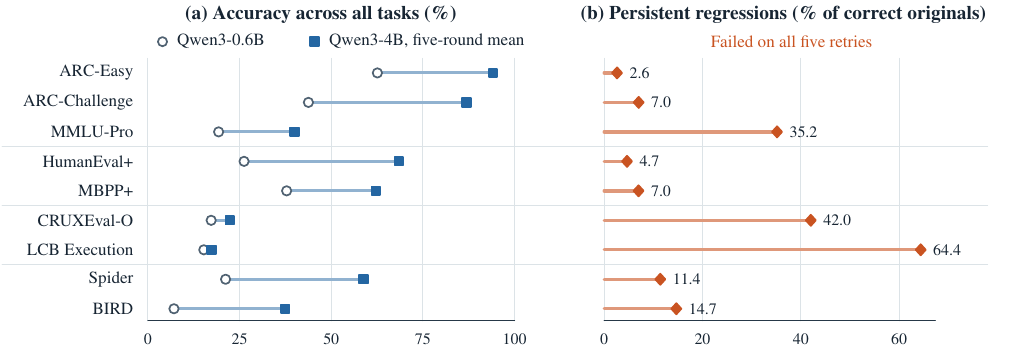}
\caption{\textbf{Higher accuracy can conceal frequent regressions.} (a) Accuracy of the original answers and mean accuracy across five retry rounds, before screening. (b) Among correct originals, the fraction missed in all five rounds. On LiveCodeBench Execution, the larger model gains ten answers per round on average, yet misses 47 of the 73 original successes in every round.}
\label{fig:exposure}
\end{figure*}

\begin{abstract}
Language model services can retry difficult requests with a larger model. Because a retry can spoil a correct answer, the service must decide how far to proceed down a ranked list. Operators often compare spending caps and prices before committing, yet a risk guarantee for each setting can fail after selection. Calibrating a single penalty for all settings protects this comparison but can discourage profitable retries. We introduce \emph{Select}, a framework that separates conformal calibration from spending. We first calibrate a baseline policy, \emph{Surface}, on exchangeable batches to control the probability that any recommendation fails to cover its cost or match a fallback that replaces only known errors. Since purchases share outcomes, we can propagate gain bounds to lengths the baseline never chooses. Select maximizes predicted net utility over certified lengths while preserving Surface's joint failure event. We characterize how retaining more calibration records changes the set of valid decisions and derive the exact range of gains on the extra calls. In paired replays of 12,937 prompts across nine datasets, Select raised mean net utility from 1.19 to 2.59 while increasing mean calls from 4.15 to 9.27 at the largest cap and a price of 0.20 correct answers per call. When we checked all caps and prices jointly, both policies offered a failing choice on exactly the same 5\% of batches.
\end{abstract}

\section{Introduction}
\outlineentry{1}{\thesection. Introduction}

A coding assistant has answered forty questions about program outputs and can afford to send twenty of them to a larger model. A router can rank the questions by the expected benefit of a second attempt \citep{markovic2026batch,zhang2026aroute}. How far down that list should the assistant go? On one batch in our study, retrying the first sixteen questions adds one correct answer. The eighteenth retry spoils a correct answer and erases the gain. Since a larger model can both repair and introduce errors \citep{wang26signed}, the service must decide where to stop before it learns which calls will help and which will hurt.

A call spent on one queue can delay a request in another. An operator sharing a quota between two queues might compare several spending caps and prices for the first queue before reserving calls for the second. Suppose two proposals each fail on one batch in twenty. If they fail on disjoint batches and the failing proposal always buys more, choosing the larger purchase doubles the risk. The operator can make this choice before seeing a single grade. A natural response is to calibrate against the worst loss over all settings. Yet raising a penalty can remove the very call that repaired an earlier mistake, so even the monotonicity needed for standard conformal risk control is unclear.

We show that offering every cap restores monotonicity for any strictly increasing penalty weights. This result allows us to use conformal risk control \citep{angelopoulos2024crc} to calibrate a baseline, \emph{Surface}, over all caps and prices. A purchase must cover its cost and do at least as well as a fallback that pays for the same calls but accepts replacements only for known errors. Once we have calibrated Surface, which other purchases can we safely make? The key observation is that two purchases share every outcome up to the shorter length. If sixteen calls must repair at least one more answer than they spoil, the first fifteen cannot have a negative net gain, since the sixteenth call adds at most one. Our framework, \emph{Select}, propagates these constraints in both directions and maximizes predicted utility over certified lengths without charging the calibration penalty again.

How much freedom does calibration leave? Suppose a deterministic planner keeps only the penalty cutoff computed from 19 calibration batches at a 5\% risk target. Choosing outside the exact certified set at even one attainable input raises its worst-case risk under exchangeability to at least 95\%. Retaining the graded records can change this conclusion. We determine when a change is possible by counting unavoidable failures as each record takes a turn as the test batch. Even when the new purchase is certified, can we tell before spending whether the additional calls will pay for themselves? We compare the two purchases on the same outcome path because subtracting separate lower bounds can overstate the benefit of spending more.

We replay paired Qwen3-0.6B and Qwen3-4B answers on nine datasets. At the largest cap, Select improves mean realized utility over Surface in all 64 combinations of ranking and price. At zero price under our main ranking, it retains 92.8\% of the gain from spending the full budget while saving 7.4 calls per batch. We make three contributions:
\begin{itemize}
\item We characterize when joint failure is monotone in the penalty and compute the exact set of purchases that pass whenever Surface passes at every setting.
\item We derive sharp risk bounds for selected calibration ranks and give an exact test for individual policy changes with full records, even when scores tie.
\item We prove that Select preserves the joint failure event and compute the exact range of incremental gains on covered paths without assuming accurate forecasts.
\end{itemize}

\section{The Batch Decision}
\outlineentry{1}{\thesection. The Batch Decision}
\label{sec:bench}

\subsection{Paired Outcomes and Signed Gains}
\outlineentry{2}{\thesubsection. Paired Outcomes and Signed Gains}

We pair each of 12,937 prompts with one greedy Qwen3-0.6B answer and five sampled Qwen3-4B answers \citep{qwen32025}. Each retry sees only the prompt and defines one of five rounds. Figure~\ref{fig:exposure} shows that the larger model misses 572 of 3,689 correct originals in all five rounds. Both models consistently miss another 5,004 prompts.

Rank tasks by prompt and original answer before purchase. At rank $i$, let $Y_i^0,Y_i^1\in\{0,1\}$ grade the original and retry. A fixed screen sees both answers after purchase but neither grade. If $A_i$ indicates acceptance, the gain is
\[
 g_i=A_i(Y_i^1-Y_i^0)\in\{-1,0,1\}.
\]
Buying the first $k$ retries (a \emph{prefix}) costs $k$ calls regardless of which answers the screen accepts. The net gain is
\begin{equation}
 G_k=\sum_{i=1}^k g_i=F_k-H_k ,
 \label{eq:gain}
\end{equation}
where $F_k$ counts repairs and $H_k$ regressions. A shared order, screen and set of retries fix $G_k$ for every proposal.

\subsection{Two Comparisons for Each Purchase}
\outlineentry{2}{\thesubsection. Two Comparisons for Each Purchase}

Fix a horizon $K$ between one and the batch size. The operator sets an integer cap $B\in\{0,\ldots,K\}$ and price $c\ge0$ in correct answers per call. Consider buying $k\le B$ retries.

\noindent \textbf{Keep the originals.}
Relative to spending nothing, the purchase earns utility $U_k(c)=G_k-ck$. Breaking even requires $G_k\ge ck$. Expiring credits have $c=0$, whereas at $c=.10$ ten calls must add at least one correct answer.

\noindent \textbf{Replace only known errors.}
Set $D_i=1$ if a check before purchase certifies $Y_i^0=0$, for instance when a required option label is missing, and zero otherwise. The \emph{fallback} buys the same $k$ calls but accepts screened replacements only for flagged originals. Its gain from these calls is
\[
 P_k=\sum_{i=1}^k D_i g_i\ge0 .
\]
Both policies pay $ck$, so matching the fallback requires $G_k-P_k\ge0$. Matching a policy that \emph{buys} only the $h$ flagged calls would instead require $G_k-P_k\ge c(k-h)$. We test the former. Without flags, breaking even suffices.

\subsection{Simultaneous Risk Across Proposals}
\outlineentry{2}{\thesubsection. Simultaneous Risk Across Proposals}

A purchase fails if it falls short on either comparison,
\begin{equation}
 M_k(c)=\ind\{G_k<ck\ \text{or}\ G_k<P_k\}.
 \label{eq:mis}
\end{equation}
At $k=0$ both gains vanish, so abstention always passes.

Given calibration data and pre-purchase information, a policy $\pi$ recommends $\pi(B,c)\le B$. For $0<\alpha<1$ we require
\begin{equation}
 \Pr\!\left\{\exists\, B\le K,\ c\ge0:
 M_{\pi(B,c)}(c)=1\right\}\le\alpha .
 \label{eq:goal}
\end{equation}
We average over calibration and deployment. Selecting any proposal inherits \eqref{eq:goal}, since its failure implies a failure somewhere in the family. This allows individual regressions and excludes reranking and repeated purchases.

\section{Which Decisions Can Change?}
\outlineentry{1}{\thesection. Which Decisions Can Change?}
\label{sec:theory}

\begin{figure*}[t]
\centering
\includegraphics[width=.99\linewidth]{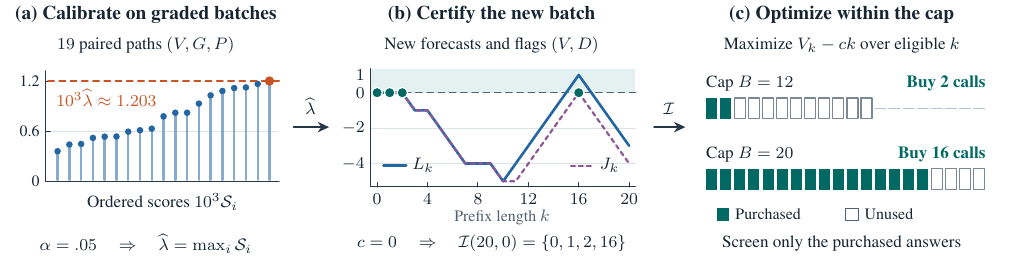}
\caption{\textbf{One calibration supports many spending decisions.} (a) At $\alpha=.05$, the largest of 19 calibration scores sets the penalty. (b) On the new batch, lower bounds $L_k$ on gain and $J_k$ on the margin over the fallback certify four lengths at $c=0$ (green dots). (c) Maximizing predicted utility over those lengths selects two calls at cap twelve and sixteen at cap twenty.}
\label{fig:method}
\end{figure*}

Let $V_k$ predict $G_k$ before purchase with $V_0=0$ and $|V_k-V_{k-1}|\le1$. Write $\uhat_k(c)=V_k-ck$. Figure~\ref{fig:method} shows how one calibration supports several spending decisions.

\subsection{When Is the Joint Loss Monotone?}
\outlineentry{2}{\thesubsection. When Is the Joint Loss Monotone?}

Fix weights $0=w_0<w_1<\cdots<w_K$. For $\lambda\ge0$ let
\begin{equation}
 \kr(B,c)=\min\arg\max_{0\le k\le B}
       \{\uhat_k(c)-\lambda w_k\}.
 \label{eq:action}
\end{equation}
Ties favor shorter prefixes and $k_\infty=0$. Increasing $\lambda$ can discard a repair. For any set of caps $\mathcal B$ containing $K$, consider the worst loss over these caps and all prices,
\begin{equation}
 \loss_{\mathcal B}(\lambda)=\sup_{B\in\mathcal B,\,c\ge0} M_{\kr(B,c)}(c).
 \label{eq:loss}
\end{equation}

\begin{theorem}[Cap and weight criterion]\label{thm:caps}
Let $m_k$ be the smallest offered cap at least $k$. For fixed weights, $\loss_{\mathcal B}$ is nonincreasing for every admissible batch and forecast if and only if, for each $1\le k\le K$, some $s\ge0$ satisfies
\[
 w_j\le w_k+s(j-k)\qquad(0\le j\le m_k).
\]
\end{theorem}

A failing winner $k$ still wins at cap $m_k$. Lowering the penalty by $\delta$ and raising the price by $\delta s$ keeps $k$ ahead and failing. Appendix~\ref{app:caps} shows how a weight below a chord can hide a failing winner until the penalty increases.

Concavity suffices for one cap. With all caps, $m_k=k$ and $s=0$ always works. Write $\loss$ for this joint loss.

\noindent \textbf{Eliminating caps and prices.}
A length $k>0$ can win exactly when it beats every $j<k$, since cap $k$ excludes all longer competitors. The exact criterion is therefore
\begin{equation}
 \exists B:\ \kr(B,c)=k
 \quad\Longleftrightarrow\quad \lambda<b_k(c),
 \label{eq:reachable}
\end{equation}
where the first tie with a shorter prefix occurs at
\begin{equation}
 b_k(c)=\min_{0\le j<k}
 \frac{V_k-V_j-c(k-j)}{w_k-w_j}.
 \label{eq:exit}
\end{equation}
The infimum of prices at which $k$ fails is
\begin{equation}
 d_k=\begin{cases}0,&G_k<P_k,\\ G_k/k,&G_k\ge P_k.\end{cases}
 \label{eq:price}
\end{equation}
In the second case $k$ breaks even at $d_k$ but fails just above that price. Let $[x]_+=\max(x,0)$ denote the positive part.

\begin{lemma}[Exact batch score]\label{thm:score}
For every $\lambda\in[0,\infty]$,
\begin{equation}
 \loss(\lambda)=\ind\{\lambda<\Sc\},\quad
 \Sc=\max_{1\le k\le K}\bigl[b_k(d_k)\bigr]_+.
 \label{eq:score}
\end{equation}
\end{lemma}
\begin{proof}
A failing winner has $\lambda<b_k(c)\le b_k(d_k)$ since $b_k$ decreases. Conversely, if $\lambda<b_k(d_k)$, set $B=k$. For $G_k<P_k$ take $c=0$. Otherwise continuity of the finite minimum gives $c>d_k$ close enough to retain the strict inequality. In either case $k$ wins and fails.
\end{proof}

\noindent \textbf{Standard calibration.}
Fix the ranking, forecast, flags, screen, weights and $K$ before calibration. Conditional on external training data, assume the $n+1$ batch records $(V,D,g)$ are exchangeable. Tasks within a batch may depend arbitrarily on one another. Using the first $n\ge1$ graded batches, binary CRC \citep{angelopoulos2024crc} gives
\begin{equation}
 \widehat\lambda=
 \begin{cases}
 r\text{th largest of }\Sc_1,\ldots,\Sc_n,&r\ge1,\\
 \infty,&r=0,
 \end{cases}
 \label{eq:crc}
\end{equation}
where $r=\lfloor(n+1)\alpha\rfloor$. At most $r$ of the $n+1$ scores strictly exceed the cutoff computed from the others, even with ties. Hence \emph{Surface}, the rule \eqref{eq:action} at $\widehat\lambda$, fails somewhere with probability at most $r/(n+1)$ by exchangeability.

\subsection{A Converse for Re-optimization}
\outlineentry{2}{\thesubsection. A Converse for Re-optimization}

Set $N=n+1$. Given $x=(V,D)$ and $\lambda$, let $\mathcal H_\lambda(x)$ contain the paths with $\Sc(x,g)\le\lambda$, on which Surface passes everywhere. The purchases that pass on all such paths form
\begin{equation}
 \FullSet(B,c)=\{k\le B:M_k(c)=0\ \forall g\in\mathcal H_\lambda(x)\}.
 \label{eq:exactset}
\end{equation}
A cutoff is attainable if some $n$ records yield it in \eqref{eq:crc}. Allow arbitrary forecasts satisfying the step bound, arbitrary flags and $g_i\in\{0,1\}$ at flags, $g_i\in\{-1,0,1\}$ elsewhere. Allow repeats and assume measurable joint failure events.

\begin{theorem}[Limits of re-optimization]\label{thm:limit}
Fix a deterministic policy $\pi(x,\lambda,B,c)\le B$ using only the cutoff from calibration. Define its risk as the supremum of the failure probability in \eqref{eq:goal} over exchangeable laws.
\begin{enumerate}
\item If $\pi$ always stays in $\FullSet$ at attainable cutoffs, its risk is at most $r/N$. Otherwise it is at least $1-r/N$.
\item Suppose also that at every attainable input $\pi$ matches or improves on Surface's forecast utility,
\[
 \uhat_{\pi(x,\lambda,B,c)}(c)\ge\uhat_{k_\lambda(B,c)}(c).
\]
Then in the first case the joint failure events coincide. In the second case the worst-case risk is one.
\end{enumerate}
\end{theorem}
\begin{proof}
Within $\FullSet$, failure implies $\Sc>\lambda$, giving the rank bound. An excluded choice fails on some $z=(x,g)$ with $t=\Sc(z)\le\lambda$. If $t=\lambda$ or $r=0$, take $N$ copies of $z$.

For $t<\lambda,r\ge1$, randomly permute $r$ records scoring $\lambda$ and $N-r$ copies of $z$. Each copy sees $\lambda$ and fails.

For part 2, any failing Surface choice $a>0$ still wins at cap $a$. Since $\uhat_a(c)-\uhat_j(c)>\lambda(w_a-w_j)\ge0$ for every $j<a$, dominance forces $\pi$ to buy $a$ there. This proves equality within $\FullSet$. Each high holdout sees $t<\lambda$, so Surface fails by Lemma~\ref{thm:score} and dominance forces $\pi$ to fail too.
\end{proof}

For $\alpha<1-r/N$, membership is necessary and sufficient. At $n=19,\alpha=.05$ one exception forces worst-case risk of at least 95\% under exchangeability. Proposition~\ref{prop:iid} gives the corresponding i.i.d.\ bound of 81.14\%.

\subsection{Computing the Exact Choice Set}
\outlineentry{2}{\thesubsection. Computing the Exact Choice Set}
\label{sec:invert}

Set $W_k=V_k-\lambda w_k$ for finite $\lambda$. Solving \eqref{eq:reachable} for price gives
\begin{equation}
 \lambda<b_k(c)\ \Longleftrightarrow\ c<\rho_k,\qquad
 \rho_k=\min_{j<k}\frac{W_k-W_j}{k-j}.
 \label{eq:inverse}
\end{equation}
An \emph{anchor} is a length $k>0$ with $\rho_k>0$. At cap $k$ it wins throughout $[0,\rho_k)$. All these prices constrain one integer gain. Hence $\mathcal H_\lambda(x)$ requires exactly the step constraints and the following inequalities at every anchor,
\[
 G_k\ge L_k^0=\lceil k\rho_k\rceil,\qquad Q_k=G_k-P_k\ge0.
\]
The anchor set $\mathcal A$ also includes the origin with $L_0^0=0$. At infinite penalty the origin is the only anchor.

\noindent \textbf{Propagating the constraints.}
Let $h_k=\sum_{i\le k}D_i$ and $u_k=k-h_k$. At anchor $j$, $P_j\le h_j$ gives $Q_j\ge J_j^0=[L_j^0-h_j]_+$. Crossing $\Delta_{jk}=|u_j-u_k|$ unflagged steps costs at most $\Delta_{jk}$ in gain or margin. Moving backward can undo flagged repairs. Thus $G_k\ge T_k$ and $Q_k\ge J_k$ for
\begin{align}
 T_k&=\max_{j\in\mathcal A}\{L_j^0-\Delta_{jk}-[h_j-h_k]_+\},\label{eq:totalprop}\\
 J_k&=\max_{j\in\mathcal A}\{J_j^0-\Delta_{jk}\}.\label{eq:resprop}
\end{align}
There is one further constraint. At most $u_j$ repairs can come from unflagged positions. Any remaining repairs at an earlier anchor must persist in $P_k$. Put
\[
 R_k=\max_{j\in\mathcal A,\,j\le k}(L_j^0-u_j),\qquad
 L_k^+=\max(T_k,R_k+J_k).
\]

\begin{theorem}[Exact projection]\label{thm:sharp}
For each $k$, the attainable $(P_k,Q_k)$ over $\mathcal H_\lambda(x)$ are exactly the integer pairs
\[
 R_k\le p\le h_k,\quad J_k\le q\le u_k,\quad p+q\ge T_k.
\]
One path attains $(G_k,Q_k)=(L_k^+,J_k)$. Thus
\begin{equation}
 \FullSet(B,c)=\{0\le k\le B:L_k^+\ge ck,\ J_k\ge0\}.
 \label{eq:band}
\end{equation}
\end{theorem}
\begin{proof}
Appendix~\ref{app:sharp} extends $(p,q)$ maximally in both directions to meet all anchors. Take $q=J_k$, $p=\max(R_k,T_k-J_k)$ to realize both lower bounds.
\end{proof}

\subsection{Choosing a Purchase}
\outlineentry{2}{\thesubsection. Choosing a Purchase}

For $\alpha<1-r/N$, maximizing $\uhat_k(c)$ over $\FullSet$ is pointwise optimal among uniformly valid policies of Theorem~\ref{thm:limit}. It is optimal at every $\alpha$ under forecast dominance. Our evaluated rule, \emph{Select}, drops $R_k$, uses $L_k=\max(T_k,J_k)$ and chooses
\begin{equation}
 k^\star=\min\arg\max_{\substack{0\le k\le B\\ L_k\ge ck,\ J_k\ge0}}\uhat_k(c).
 \label{eq:select}
\end{equation}
This set $\mathcal I(B,c)$ equals $\FullSet$ at $c=0$ or without flags. Appendix~\ref{app:sharp} gives a strict example with flags at $c>0$.

\begin{proposition}[Select]\label{thm:select}
Select buys at least as many calls as Surface and achieves at least its forecast utility. Their joint failure events coincide on every batch.
\end{proposition}
\begin{proof}
A positive Surface choice $a$ has $\rho_a>c$, so $L_a\ge L_a^0>ca$ and $J_a\ge0$. Zero also qualifies. Apply Theorem~\ref{thm:limit} and its strict comparison with shorter choices.
\end{proof}

\subsection{What Do More Ranks Buy?}
\outlineentry{2}{\thesubsection. What Do More Ranks Buy?}
\label{sec:more}

Reveal only scores at fixed descending ranks $l_1<\cdots<l_m$, with $l_q=r\ge1$. Append $l_{m+1}=N$. Minimize worst-case joint risk over deterministic planners choosing outside $\FullSet$ at some attainable input. Dominance is optional.

\begin{theorem}[Retained ranks]\label{thm:mainranks}
Under exchangeability the minimum is $\min_{q\le j\le m}(l_{j+1}-l_j)/N$. Under i.i.d.\ sampling with the largest $m$ scores and $r<m$, it is
\[
 \frac{n!}{(N-m)!}\frac{(N-m)^{N-m}}{N^N}.
\]
\end{theorem}
Repetition fills a rank gap. Appendices~\ref{app:ranks}--\ref{app:rankexamples} derive the i.i.d.\ cost. At $n=19,r=1$, retaining a second score reduces the i.i.d.\ minimum from $81.14\%$ to $.71\%$.

\subsection{What If We Keep All Graded Records?}
\outlineentry{2}{\thesubsection. What If We Keep All Graded Records?}
\label{sec:frequency}

Now require forecast dominance everywhere. Pool the calibration multiset $C$ with $z=(x,g)$. Let $m_z$ count copies of $z$ in this pool and $b_z$ count scores strictly above its $(r+1)$st largest. Allow flags and ties, with $r\ge1$.

\begin{theorem}[Full calibration data]\label{thm:frequency}
At a fixed $(C,x,B,c)$, a deterministic symmetric planner valid under every exchangeable law can choose $k$ if and only if its forecast matches or beats Surface's and every feasible $g$ satisfies
\begin{equation}
 g\in\mathcal H_{\widehat\lambda}(x),\ M_k(c)=1\ \Longrightarrow\ b_z+m_z\le r .
 \label{eq:pool}
\end{equation}
\end{theorem}
\begin{proof}
Uniformly permute the pooled records. Dominance forces the $b_z$ strict exceedances to fail. If a covered $z$ fails at $k$, each of its $m_z$ copies sees the same calibration multiset and fails as well. These holdouts are disjoint from the strict exceedances, so their combined count cannot exceed $r$. Conversely, change Surface only at the stated input. Within any affected pool, only copies of the held-out record can add failures. Hence \eqref{eq:pool} suffices by exchangeability.
\end{proof}

If calibration scores at $r,r+1$ differ and no test path hits the cutoff, $b_z=r$ on covered paths. Then $U^+=\max_{k\in\FullSet}\uhat_k(c)$ is optimal. Changes can compete for one slot at ties. Appendix~\ref{app:pool} tests for ties on the replay grid.

\noindent \textbf{How often can a planner beat $U^+$?}
Allow ordered calibration data. Fix $(B,c)$. For any law $P$, let $p$ be the largest over $k$ of the probability under $P^{\otimes N}$ of buying $k$ and beating $U^+$. Some $Q$ preserving the $(V,D)$ marginal satisfies
\begin{equation}
 R_\pi(Q)\ge r/N+d_n p-\delta_r(Q),\quad d_n=n^n/N^N ,
 \label{eq:frequency}
\end{equation}
where $R$ is i.i.d.\ joint risk and $\delta_r=r/N-R_{\rm Surface}$. Replace each outcome independently with probability $1/N$ by a lowest-scoring path failing at the maximizing length, if available. Replacing only the test outcome adds a failure whenever that length beats $U^+$. Appendix~\ref{app:frequency} gives a flagged example attaining equality at $p=1$ without ties and shows how ties can absorb the entire increase.

Appendices~\ref{app:diffuse}--\ref{app:local} show that for atomless scores under $P$, validity at $r/N$ over \emph{all} laws with this input marginal forces $p=0$, even with flags or singular forecasts.

\begin{table*}[t]
\centering
\caption{\textbf{Calibration scope and spending under a common ranking.} At $B=K$ we report mean calls, realized gain $G$ or utility $U$, and failure rate \eqref{eq:mis}. The last two columns count batches (\%) with a failure at \emph{any} cap on the grid $c\in\{0,.10,.20,.30\}$ or over all $c\ge0$ (dash denotes unreported). All policies use Relative and the same screen. The last three share one cutoff at $\alpha=.05$.}
\label{tab:main}
\small\setlength{\tabcolsep}{2.1pt}
\begin{tabular*}{\linewidth}{@{\extracolsep{\fill}}llrrrrrrrr@{}}
\toprule
& &\multicolumn{3}{c}{$B=K$, $c=0$}&\multicolumn{3}{c}{$B=K$, $c=.20$}&\multicolumn{2}{c}{Any cap, fail (\%)}\\
\cmidrule(lr){3-5}\cmidrule(lr){6-8}\cmidrule(l){9-10}
Rule & Calibration scope &Calls&$G$&Fail (\%)&Calls&$U$&Fail (\%)&Grid&All prices\\
\midrule
\rowfile allocation.tex
\bottomrule
\end{tabular*}
\end{table*}

\subsection{What Can the Extra Calls Earn?}
\outlineentry{2}{\thesubsection. What Can the Extra Calls Earn?}

Let Surface buy $a$ and Select buy $k$ at the same setting.

\begin{theorem}[Exact incremental gains]\label{thm:gains}
For any flags and increasing weights let $d=k-a$, $v=u_k-u_a$ and
\[
 H=\max\{T_k,\max(R_k,h_a)+\max(J_k,u_a-v)\}.
\]
Over $\mathcal H_{\widehat\lambda}(x)$, $G_k-G_a$ takes exactly the integers from $H-a$ to $d$. Subtract $cd$ for utility. These intervals cover all settings simultaneously with probability at least $1-r/N$.
\end{theorem}
\begin{proof}
Set the first $a$ steps to one. This preserves coverage and the difference. Thus $P_k\ge h_a$, $Q_k\ge u_a-v$. Conversely, the maximal backward extension of Theorem~\ref{thm:sharp} saturates the first $a$ steps under these two restrictions. The smallest attainable total at $k$ is $H$. Appendix~\ref{app:increment} fills the interval by raising later steps one unit at a time.
\end{proof}

At $B=K,c=0$ the range is $[-v,d]$. At $.05$ in Figure~\ref{fig:balance}, the range of extra utility is $[.20,15.20]$. The realized $.20$ hits the lower bound despite a forecast error of $3.84$ answers.

\noindent \textbf{Forecast accuracy only on the extra calls.}
Let $\eta=(G_k-G_a)-(V_k-V_a)$. For $r\ge1$, optimality of $a$ bounds the gain in utility by $\widehat\lambda(w_k-w_a)+\eta$. At $B=K,c=0$ no positive anchor lies beyond $a$, so $v\le a$ and $a\ge(k-f)/2$ for $f=d-v$ extra flags. Thus with replay weights
\[
 1000\widehat\lambda\big(\sqrt{k}-\sqrt{(k-f)/2}+.001\big)+\eta .
\]
For $w_i=i^\gamma$, $0<\gamma\le1$, we get $G_k-G_a\le f+C_\gamma(k-f)+1+\eta$, with $C_\gamma=\max_{1/2\le x\le1}(2x-1)(x^{-\gamma}-1)$. Appendices~\ref{app:scaled}--\ref{app:flagscale} prove sharpness without flags even for bounded $\eta$. For square-root weights a growing cutoff permits linear gains with $C_{1/2}\simeq .07855$.

\section{Risk and Utility in Paired Replays}
\outlineentry{1}{\thesection. Risk and Utility in Paired Replays}
\label{sec:eval}

Algorithm~\ref{alg:select} implements Select via \eqref{eq:select}. Its feasible set is exact at zero price but can be conservative at positive prices.

\subsection{Experimental Design}
\outlineentry{2}{\thesubsection. Experimental Design}

\noindent \textbf{Decision inputs.}
Our main ranking, Relative, combines predicted repairs and regressions with small-model agreement. Only the screen sees retry answers. After rejecting invalid retries and identifiable ties, it accepts for flagged originals or when repair appears likelier than regression.

For each target we train on other datasets, excluding both ARC sets for either ARC target. An out-of-fold screen labels accepted repairs and regressions. Summed differences in their predicted probabilities give $V_k$. Relative and $V$ use five extra small-model samples per task. Appendix~\ref{app:protocol} explains why our budget counts only large-model retries.

\noindent \textbf{Randomization.}
Within each dataset and round, split $N$ randomly ordered tasks into 20 batches of size $s=\lfloor N/20\rfloor$, dropping the remainder. Rank within batches. Calibrate each holdout on the other 19 using $\alpha=.05$, $K=\min(50,s)$ and $w_k=\operatorname{round}(1000\sqrt{k})$. Given fixed records and rules, the 20 batches are exchangeable. We weight 450,000 dependent rotations equally at each setting across nine datasets, five rounds and 500 partitions per round. These rotations reuse 64,685 retries. Ranking coefficients were chosen on this archive, limiting generalization.

\noindent \textbf{Policies.}
Full spends the cap. Signed maximizes $V_k-ck$. Appendix~\ref{app:scope} derives Reach for one setting and Caps for one price across caps. Surface retains the joint penalty. Lower and Select maximize $L_k-ck$ and $V_k-ck$ over $\mathcal I(B,c)$, respectively. All three protect all settings. Appendix~\ref{app:lower} shows why Lower can change the joint failure event.

\subsection{What Does Flexibility Cost?}
\outlineentry{2}{\thesubsection. What Does Flexibility Cost?}

\noindent \textbf{Changing the objective.}
Table~\ref{tab:main} reports mean utility at $B=K,c=.20$. Surface earns 1.19 on 4.15 calls, Lower 1.58 on 5.34 and Select 2.59 on 9.27. Select gains 1.40 after paying for 5.12 extra calls, while failure at this setting rises from .09\% to .81\%. Across rounds its mean utility ranges from 2.34 to 2.86 and mean calls from 8.19 to 10.50.

\noindent \textbf{Why the grid matters.}
Surface and Select fail somewhere on the same 22,500 rotations. Each partition has a unique maximum score, so exactly one holdout exceeds its cutoff, giving $5\%$. The other 19 holdouts retain the unique maximum. A planner satisfying Theorem~\ref{thm:frequency} can exceed $U^+$ only if some feasible outcome on the held-out batch would tie that maximum. Observed scores cannot exclude this. Appendix~\ref{app:price} shows how Select can move failures onto the four-price grid, raising the rate from 1.97\% to 4.48\%.

\noindent \textbf{Changing scope.}
Fixing $B=K,c=.20$ in advance, Reach earns 4.08 with 2.96\% failures. Across all caps and four prices, 26.73\% of rotations offer a failing choice. With the same objective, this falls to 11.40\% for Caps and 1.97\% for Surface. Broader protection costs utility here.

\noindent \textbf{Expiring credits.}
At $c=0$ the hindsight optimum averages 12.16 answers against Full's 11.89. Select retains 92.8\% of Full's gain on 30.30 of 37.67 calls. Lower improves the mean certificate from 3.34 to 4.01 yet earns 9.82 against Select's 11.03. Improving the bound can cost utility.

\begin{figure*}[t]
\centering
\includegraphics[width=\linewidth]{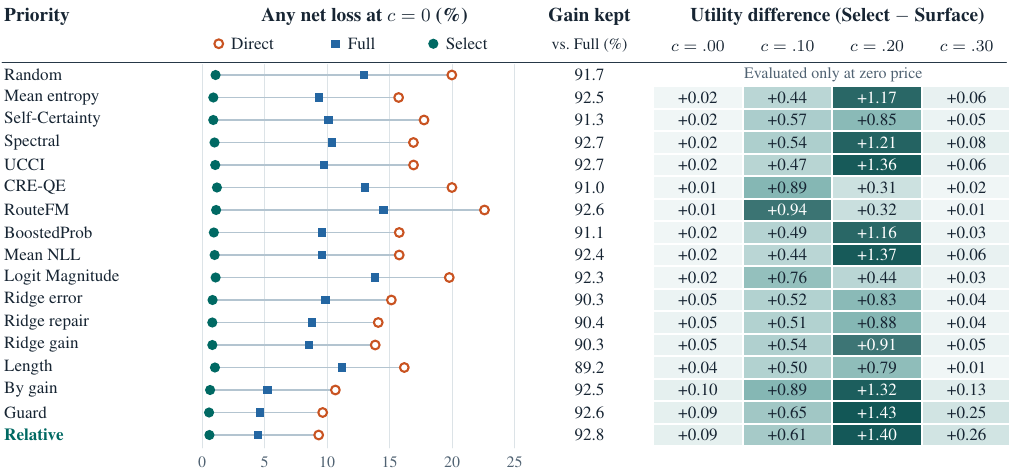}
\caption{\textbf{Screening, ranking and spending.} Left, percentage of batches with $G<0$ at any cap when $c=0$. Direct accepts every retry. Full and Select use the screen. Middle, Select's mean gain relative to Full's at $B=K,c=0$. Right, mean realized utility of Select minus Surface at $B=K$ under a shared cutoff for each ranking. Darker cells indicate larger differences.}
\label{fig:rank}
\end{figure*}

\subsection{Does the Ranking Drive the Result?}
\outlineentry{2}{\thesubsection. Does the Ranking Drive the Result?}

We compare sixteen uncertainty, routing, repair and gain rankings, plus a random order at zero price. We recalibrate each order with the same forecast and screen.

\noindent \textbf{Screening and allocation.}
Figure~\ref{fig:rank} measures net loss at any cap, a narrower event than \eqref{eq:mis} since net gains can trail the fallback. With mean token negative log likelihood (NLL), direct replacement loses answers at some cap on 15.77\% of batches. Screening reduces this to 9.60\% and Select to 1.00\%. Across rankings at full cap, Select retains 89.2--92.8\% of Full's gain while saving 17.8--23.5\% of its calls.

\noindent \textbf{Re-optimization within rankings.}
At $B=K$, Select spends and earns more on average than Surface in all 64 ranking--price combinations. Mean improvements are .04, .61, .98 and .07 at $0,.10,.20,.30$. Long prefixes often win at zero but seldom qualify at $.30$. Figure~\ref{fig:balance} shows how the penalty deters profitable calls at intermediate prices.

Across 576 dataset--ranking--price comparisons Select wins 463, ties 69 and loses 44. Proposition~\ref{thm:select} orders forecasts only. At $.20$, replacing Relative with entropy raises Select's mean utility from 2.59 to 3.42. Validity applies separately to each ranking fixed before calibration.

\begin{figure*}[t]
\centering
\includegraphics[width=\linewidth]{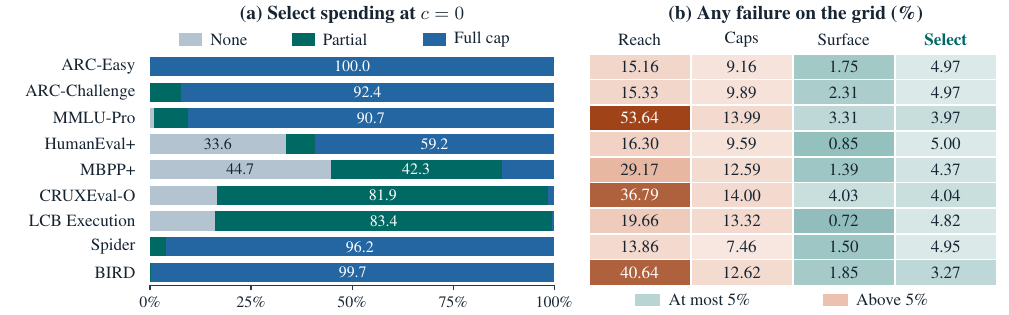}
\caption{\textbf{Spending and exposure by dataset.} (a) Fractions of deployments in which Select spends none, part or all of $K$ at zero price. (b) Percentage with at least one failure across all caps and four prices. Orange marks rates exceeding the 5\% risk target. Throughout the comparison we fix the Relative ranking and use calibration and deployment batches drawn from the same dataset.}
\label{fig:task}
\end{figure*}

\subsection{Where Do the Savings Come From?}
\outlineentry{2}{\thesubsection. Where Do the Savings Come From?}
\label{sec:credits}

At zero price with Relative, Surface abstains on 27.41\% of deployments and spends partially on 15.36\%. Select abstains less (12.45\%) and buys partially more often (26.11\%). Appendix~\ref{app:inside} shows that partial purchases save 19 calls but lose 1.61 answers on average relative to Full.

Figure~\ref{fig:task} shows the variation. Select uses nearly all 50 calls on ARC-Easy. On LiveCodeBench Execution it buys only 3.29 of 23 and gains .63 answers against Full's 2.36. Reach's lowest grid failure rate is 13.86\% on Spider. Select stays at or below 5\% everywhere. Raising the cap reduces Select's gain at least once on 35.41\% of zero-price paths, even though only .59\% ever fall below the original score.

\begin{table}[t]
\centering
\caption{\textbf{Two quotas under one calibration.} Mean calls, gain $G$ and bound $L$ at $c=0$, $K=\lfloor .50s\rfloor$. Full spends $B$ calls.}
\label{tab:percent}
\small\setlength{\tabcolsep}{1pt}
\begin{tabular*}{\linewidth}{@{\extracolsep{\fill}}lrrrrr@{}}
\toprule
&\multicolumn{2}{c}{Full}&\multicolumn{3}{c}{\ours{Select}}\\
\cmidrule(lr){2-3}\cmidrule(lr){4-6}
Quota & $B$ & $G$ & Calls & $G$ & $L$ \\
\midrule
30\% &21.00&7.49&17.99&6.81&2.01\\
50\% &35.56&11.64&32.32&11.03&4.40\\
\bottomrule
\end{tabular*}
\end{table}

\noindent \textbf{Comparing two quotas.}
Table~\ref{tab:percent} compares caps $B=\lfloor .30s\rfloor$ and $\lfloor .50s\rfloor$ with one calibration at $K=\lfloor .50s\rfloor$. Caps can exceed 50. Raising the quota from 30\% to 50\% adds 4.22 correct answers for about 14.3 more calls on average. Gain rises on 66.48\% of replays and falls on .42\%. Each purchase faces its own fallback, so both can pass even when the larger earns less. Appendix~\ref{app:curves} reports a decline on 2.04\% of CRUXEval-O replays despite higher mean gain.

\noindent \textbf{What the extra calls guarantee.}
For the forty programs at zero price, raising the cap from twelve to twenty moves Select from two calls to sixteen. The gain bounds rise from zero to one, yet the first two calls could already account for that gain. Theorem~\ref{thm:gains} gives a sharp lower bound of zero on the difference. At price $.05$ Surface abstains. On the coverage event, sixteen calls then earn at least $1-16(.05)=.20$ more utility than Surface. Appendix~\ref{app:increment} derives this bound, which the batch in Appendix~\ref{app:case} attains.

\noindent \textbf{Cost of calibration.}
Collecting $19K$ graded pairs costs about 716 calls on average. Whether saving 7.4 calls per deployment at zero price offsets this cost depends on reuse, grading and latency. Appendix~\ref{app:utility} treats unequal costs.

\section{Related Work}
\outlineentry{1}{\thesection. Related Work}

\noindent \textbf{Allocating inference under risk constraints.}
Batch routers allocate shared budgets \citep{lai26types,markovic2026batch} by predicting benefit \citep{zhang2026aroute}, separating repairs from regressions \citep{wang26signed} or valuing probes \citep{subramanian2026glance}. Conformal cascades control exits, costs and accepted errors \citep{wang26thinking,li2026factorroute,sun2026compcrc}. BABR certifies a chosen policy \citep{li26babr}, while paired recommendations calibrate changes from a baseline \citep{qiao26paired}. Given a ranking, we protect the choice of length.

\noindent \textbf{Calibrating a family of decisions.}
Conformal decision theory calibrates a planner for a given loss \citep{lekeufack24cdt}. Nonmonotone losses admit upper envelopes \citep{angelopoulos2024crc}, excess risk bounds \citep{angelopoulos2026nonmonotonic,aldirawi2026losses} or a sweep over winning intervals \citep{mohanty26batch}. Theorem~\ref{thm:caps} identifies when offering more caps restores monotonicity, and Lemma~\ref{thm:score} computes the DISC inclusion score \citep{bao2026disc}. Batch inference targets aggregates \citep{lee2024batch}, while simultaneous discovery bounds and conformal testing permit selection after inspecting proposals \citep{song2026everywhere,wang2024selection}. Here the chosen prefix determines the aggregate.

\noindent \textbf{Re-optimization after calibration.}
Prediction sets support robust decisions \citep{johnstone2021uncertainty,yeh2024end} under laws consistent with coverage \citep{kiyani2025decision,wang2026optimal}. Here one law must generate both the calibration records and the test batch. While \citet{zheng2026counter} couple coverage to a counterfactual policy, we keep the score fixed as the policy changes. Appendix~\ref{app:connections} specializes the loss closure and leave-one-out test of \citet{bai2026closure}. For signed prefixes, the common order lets us compute that closure by integer projection and compare two purchases on the same path. With selected ranks, configuration probabilities \citep{vovk2025randomness} determine the risk of an exception. With full records, we count unavoidable failures for each pooled sample and bound the cost of frequent improvements while holding the input distribution fixed.

\section{Conclusion}
\outlineentry{1}{\thesection. Conclusion}
A service that compares retry budgets must decide which purchases meet its risk target and how to choose among them. Ranking the eligible purchases by the penalized forecast used for calibration can deter profitable calls. Surface uses the penalty to calibrate a family of recommendations. Select translates those recommendations into constraints on shared outcomes and ranks the certified purchases by predicted utility. The two policies fail on exactly the same batches when all caps and prices are considered, even though their failure rates at an individual setting can differ.

The difference is clearest in the forty-question example. At a price of $.05$ correct answers per call, Surface buys nothing. Select buys sixteen calls because a certified gain of one answer covers their total cost of $.80$. The realized gain is exactly one, well below the forecast of $4.84$, yet the purchase earns $.20$ in net utility. The same calculation explains why the certificate stops supporting sixteen calls above a price of $1/16$. Across the nine datasets, re-optimization likewise helps most at intermediate prices, where the calibration penalty often deters purchases that can pay for themselves.

When both policies already buy calls, comparing their separate gain certificates can overstate the value of extending the purchase. Theorem~\ref{thm:gains} compares both purchases on each covered path and bounds the contribution of the extra calls. An operator can therefore distinguish an extension that pays for itself on every covered path from one whose appeal depends on the accuracy of the forecast. In the latter case, the added calls can reduce utility even though the purchase as a whole covers its cost and matches the fallback.

\clearpage


\makeatletter
\g@addto@macro{\UrlBreaks}{\do\-}
\makeatother
\pdfbookmark[1]{References}{paperrefs}
\bibliography{references}
\bibliographystyle{icml2027}
\onecolumn
\appendix
\raggedbottom
\section{From a Fixed Budget to Simultaneous Calibration}
\outlineentry{1}{\thesection. From a Fixed Budget to Simultaneous Calibration}
\label{app:scope}

Reach, Caps and Surface share \eqref{eq:action}. At a fixed cap, a longer prefix can prevent a failing prefix from winning. Lowering the cap removes that protection. Varying the price can expose further failures. Table~\ref{tab:scopes} compares the scores used in \eqref{eq:crc}.

\begin{table}[!ht]
\centering
\caption{\textbf{Which settings may change after calibration?} Each row fixes the ranking, forecast, screen, flags, weights and horizon. Lower and Select reuse the Surface cutoff and change only the final choice of how many calls to buy.}
\label{tab:scopes}
\begin{tabular*}{\linewidth}{@{\extracolsep{\fill}}llll@{}}
\toprule
Rule & Fixed in advance & Free to choose & Score for one graded batch \\
\midrule
Reach & $B,c$ & Neither & $\Rc(B,c)$ over reachable failing prefixes \\
Caps & $c$ & $B$ & $\mathcal C(c)$ over all failing prefixes \\
Surface & Neither & $B,c$ & $\Sc=\sup_{c\ge0}\mathcal C(c)$ \\
\bottomrule
\end{tabular*}
\end{table}

\subsection{One Cap and One Price (Reach)}
\outlineentry{2}{\thesubsection. One Cap and One Price (Reach)}

Fix $B,c$. Shorter prefixes give the strict upper endpoint $b_k(c)$ in \eqref{eq:exit}. Longer ones give the inclusive lower endpoint
\[
 a_k(B,c)=\max\left(\{0\}\cup
 \left\{\frac{V_j-V_k-c(j-k)}{w_j-w_k}:k<j\le B\right\}\right).
\]
Thus $k>0$ wins on $[a_k(B,c),b_k(c))$ because ties favor shorter prefixes. Let $\mathcal F(B,c)$ contain the failing $1\le k\le B$ with nonempty intervals. The rightmost endpoint over the failing prefixes determines the monotone envelope,
\[
 \Rc(B,c)=\max\bigl(\{0\}\cup\{b_k(c):k\in\mathcal F(B,c)\}\bigr),\qquad
 \sup_{\gamma\ge\lambda}M_{k_\gamma(B,c)}(c)=\ind\{\lambda<\Rc(B,c)\}.
\]
Indeed, a failing interval with $b_k(c)>\lambda$ contains $\gamma=\max\{\lambda,a_k(B,c)\}$. Any failing $\gamma\ge\lambda$ lies below its right endpoint. Reach uses this CRC envelope in \eqref{eq:crc} with the affine sweep \citep{angelopoulos2024crc,mohanty26batch}.

\subsection{All Caps at a Fixed Price (Caps)}
\outlineentry{2}{\thesubsection. All Caps at a Fixed Price (Caps)}

At cap $k$, $a_k(k,c)=0$, so every failing prefix with $b_k(c)>0$ becomes reachable. It follows that
\[
 \mathcal C(c)=\max\bigl(\{0\}\cup\{b_k(c):1\le k\le K,\ M_k(c)=1\}\bigr),\qquad
 \max_{B\le K}M_{k_\lambda(B,c)}(c)=\ind\{\lambda<\mathcal C(c)\}.
\]
Taking the supremum over prices recovers $\Sc$ in Lemma~\ref{thm:score}, even when the limiting price is safe.

\noindent \textbf{The cost of broader protection.}
Since $\Rc(B,c)\le\mathcal C(c)\le\Sc$ on each batch, their order statistics obey the same inequalities. All three rules abstain for $r=0$. Otherwise, if $\lambda_1<\lambda_2$ yield winners $k_1,k_2$, adding their optimality inequalities gives $(\lambda_2-\lambda_1)(w_{k_1}-w_{k_2})\ge0$. Thus $k_1\ge k_2$, and optimality at $\lambda_1$ gives $V_{k_1}-ck_1\ge V_{k_2}-ck_2$. This orders calls and forecasts for Reach, Caps and Surface. Realized utility depends on the hidden gains, and Select changes the final objective.

\subsection{Which Caps Restore Monotonicity?}
\outlineentry{2}{\thesubsection. Which Caps Restore Monotonicity?}
\label{app:caps}

For Theorem~\ref{thm:caps}, prices span $[0,\infty)$. If $k$ wins at any cap it wins at the smallest feasible cap $m_k=\min\{B\in\mathcal B:B\ge k\}$. On the weights through this cap, the nonnegative slopes supporting the point $(k,w_k)$ from above satisfy
\[
 \max\left(\{0\}\cup\left\{\frac{w_j-w_k}{j-k}: k<j\le m_k\right\}\right)
 \ \le\ s\ \le\
 \min_{0\le i<k}\frac{w_k-w_i}{k-i}.
\]
Thus the condition can be checked from the caps and weights before seeing either forecasts or grades.

\begin{proof}[Proof of Theorem~\ref{thm:caps}]
For sufficiency, let $k>0$ win and fail at finite $\lambda$, price $c$ and an offered cap. Use cap $m_k$, supporting slope $s$ and $0\le\delta\le\lambda$. On replacing $(\lambda,c)$ by $(\lambda-\delta,c+\delta s)$, the advantage of $k$ over $j\le m_k$ changes by
\[
 \delta\bigl[w_k+s(j-k)-w_j\bigr]\ge0 .
\]
All strict comparisons against shorter prefixes remain strict, and ties with longer ones still favor $k$. The price has only increased, so $k$ still fails. This proves monotonicity, including the endpoint at infinity where the loss vanishes.

For necessity, suppose the slope interval is empty. Strictly increasing weights give $0\le i<k<j\le m_k$ with
\[
 s=\frac{w_j-w_i}{j-i},\qquad e=w_i+s(k-i)-w_k>0.
\]
Use no flags. Set $G_k=0$, $G_j=1$, and $G_i=1$ if $i>0$. All other gains vanish. These increments are admissible. Choose $a>0$ and $b\ge0$, with $b=0$ for $i=0$ and $b>0$ otherwise, small enough that $b+aj\le1$. Set
\[
 V_\ell=b+a\ell\quad(\ell\in\{i,k,j\}),\qquad V_\ell=0\quad\text{otherwise}.
\]
This construction ensures that $V_0=0$ and all forecast increments have magnitude at most one.

At penalty zero any cap admitting $k$ admits both $i$ and $j$ by the definition of $m_k$. At prices below $a$, $j$ beats $k$. At and above $a$, $i$ beats $k$ or wins their tie. Only the origin or a positive endpoint with gain one can win. Every such endpoint covers its cost because winning against zero requires $c\ell<V_\ell\le1$. Thus $\loss_{\mathcal B}(0)=0$ for every price and offered cap.

Now take a sufficiently small $\lambda>0$ and price $c=a-\lambda s>0$ at cap $m_k$. The endpoints tie at objective value $b+\lambda(si-w_i)$, which is positive for small $\lambda$ if $i>0$ and zero if $i=0$. Prefix $k$ beats both by $\lambda e$, and all other competitors have nonpositive objective. The unique winner $k$ has gain zero and pays $ck>0$. Its failure proves $\loss_{\mathcal B}(\lambda)=1$.
\end{proof}

\noindent \textbf{Two calls suffice.}
Let $\mathcal B=\{2\}$, $w=(0,1,3)$, $V=(0,.4,.8)$ and $G=(0,0,1)$ with no flags. At $\lambda=0$, two calls win below price $.4$ and zero wins thereafter, always passing. At $\lambda=.2,c=.1$, the objectives are $0,.1,0$, so one call wins and loses $.1$. At infinite penalty the rule passes again. Offering cap one exposes the failure at zero penalty. A price grid can preclude the shift in the sufficiency proof, but with all caps $s=0$ works without a shift.

\section{Why Calibration Scope Matters}
\outlineentry{1}{\thesection. Why Calibration Scope Matters}
\label{app:two}

\subsection{Disjoint Failures on a Finite Population}
\outlineentry{2}{\thesubsection. Disjoint Failures on a Finite Population}

Set $K=2$, $w=(0,1,1.4)$, $V=(0,.2,.4)$, $P=0$ and $c=0$. Permute twenty two-task batches uniformly. Use nineteen for calibration at $\alpha=.05$ and the last for deployment, so each cap uses its largest calibration score.
\[
 \begin{array}{c@{\qquad}c@{\qquad}cc@{\qquad}cc}
 \text{Type}&\text{Multiplicity}&G_1&G_2&\Rc(1,0)&\Rc(2,0)\\
 \hline
 \mathrm{I}&1&-1&0&.2&0\\
 \mathrm{II}&1&0&-1&0&.4/1.4\\
 \mathrm{III}&18&0&0&0&0
 \end{array}
\]
At cap one, a retry wins for $\lambda<.2$. Only type I fails, precisely when held out, since otherwise the cutoff $.2$ favors zero. At cap two, a single retry would require both $\lambda<.2$ to beat zero and $\lambda\ge.5$ to match two calls. These requirements are incompatible. Two calls therefore win exactly when $\lambda<.4/1.4$, and only type II fails when held out.

The recommendations are $(1,0)$, $(0,2)$ and $(0,0)$ for held-out types I, II and III, respectively. Each cap fails with probability $1/20$. Taking the larger purchase fails on both exceptional holdouts with probability $2/20$, without observing any grade. Joint calibration assigns scores $.2$ and $.4/1.4$ to types I and II, so only type II can exceed the shared cutoff.

\subsection{Why Comparing Only with Abstention Can Be Conservative}
\outlineentry{2}{\thesubsection. Why Comparing Only with Abstention Can Be Conservative}

Keeping only $j=0$ in \eqref{eq:exit} gives $\Sc_{\rm zero}=\max_{1\le k\le K}[(V_k-kd_k)/w_k]_+\ge\Sc$. With the same weights, $V=(0,.9,.95)$, $G=(0,1,0)$ and $P=0$, we have $d_1=1$, $b_1(d_1)=-.1$ and $d_2=0$. Comparing the two penalties gives
\[
 \Sc=b_2(0)=\min\{.95/1.4,\ (.95-.9)/(1.4-1)\}=.125
 \quad\text{while}\quad \Sc_{\rm zero}=.95/1.4 .
\]
Two calls fail exactly at positive prices. For intermediate penalties they beat abstention at small positive prices but lose to one call. With $G=(0,0,-1)$, both failure thresholds are zero and one call contributes $.9$ to both scores, closing the gap.

\subsection{Why the Choice of Objective Matters for Equality}
\outlineentry{2}{\thesubsection. Why the Choice of Objective Matters for Equality}
\label{app:lower}

Take $K=2$, $\widehat\lambda=0$, $V=(0,.1,.2)$ and $G=(0,1,0)$ with no flags. Both lengths have $\rho_k=.1$ and $L_k=J_k=1$. At $B=2,c=.05$, Surface and Select buy two calls and fail. Lower maximizes $L_k-ck$, so one call beats two at every positive price. It can always abstain and earns nonnegative utility at all prices here. Thus changing objectives can preserve validity while changing the failure event. Proposition~\ref{thm:select} uses the forecast objective to recover each Surface winner at its own cap.

\section{Computing the Simultaneous Bounds}
\outlineentry{1}{\thesection. Computing the Simultaneous Bounds}
\label{app:prop}

\subsection{The Evaluated Policy}\label{app:evalpolicy}
\outlineentry{2}{\thesubsection. The Evaluated Policy}

Algorithm~\ref{alg:select} separates calibration, proposals and purchase. Two passes evaluate \eqref{eq:totalprop}--\eqref{eq:resprop} for all lengths at once.

\begin{algorithm}[!ht]
\caption{Select for one ranking and screening rule}
\label{alg:select}
\begin{algorithmic}[1]
\REQUIRE Fixed ranking, forecast, flag and screening rules, horizon $K$, weights $w$, level $\alpha$, $n$ graded batches.
\STATE \textbf{Calibration.} On each of the $n$ graded batches, compute $V,G,P$ in the fixed order.
\STATE Compute the critical scores $\Sc_i$ from \eqref{eq:exit}--\eqref{eq:score} and the single cutoff $\widehat\lambda$ from \eqref{eq:crc}.
\STATE \textbf{New batch.} Compute $V,D$ through $K$ using only pre-purchase features.
\STATE Compute $h_k=\sum_{i=1}^k D_i$. Set $T_0=J_0=0$ and $T_k=J_k=-K$ for $1\le k\le K$.
\IF{$\widehat\lambda<\infty$}
\FOR{$k=1,\ldots,K$}
\STATE Compute $\rho_k$ by \eqref{eq:inverse}.
\IF{$\rho_k>0$}
\STATE $T_k\gets\lceil k\rho_k\rceil$ and $J_k\gets\max(0,T_k-h_k)$.
\ENDIF
\ENDFOR
\ENDIF
\STATE Run the forward and backward passes below. Set $L_k\gets\max(T_k,J_k)$ at every position.
\STATE \textbf{Proposal.} For each requested $(B,c)$ output $k^\star$ from \eqref{eq:select} and the utility bound $L_{k^\star}-ck^\star$.
\STATE \textbf{Purchase.} After the operator chooses, buy just that prefix and screen the purchased answers.
\end{algorithmic}
\end{algorithm}

\noindent \textbf{Forward pass.}
Visit $i=1,\ldots,K$. Flags cannot lower either bound. Other steps cost at most one unit, giving
\[
 T_i\gets\max(T_i,T_{i-1}-(1-D_i)),\qquad
 J_i\gets\max(J_i,J_{i-1}-(1-D_i)).
\]
By induction, the two arrays now maximize the terms in \eqref{eq:totalprop} and \eqref{eq:resprop} over anchors $j\le i$.

\noindent \textbf{Backward pass.}
Visit $i=K,\ldots,1$. Removing a flagged retry can undo a repair but leaves the margin unchanged. Hence
\[
 T_{i-1}\gets\max(T_{i-1},T_i-1),\qquad
 J_{i-1}\gets\max(J_{i-1},J_i-(1-D_i)).
\]
This adds the right anchors. A detour past a destination and back only subtracts nonnegative quantities, so the two passes recover the maxima in $O(K)$ time. Direct score and anchor calculations each take $O(K^2)$ time per batch and $O(K)$ memory.

\noindent \textbf{Endpoints.}
By \eqref{eq:inverse} with $k-1$, $\rho_k\le1$, so $L_k^0\le k$. For $\widehat\lambda=\infty$, only the origin contributes, giving $L_k=J_k=-u_k$. Only zero qualifies for $c>0$. At $c=0$ a leading run of flags also qualifies since both policies agree there.

\noindent \textbf{Tightness of the margin bound.}
One path attains $Q_k=J_k$ for every $k$. Indeed $J_j^0\le u_j$ gives $J_0=0$. By \eqref{eq:resprop}, $J$ is integer valued, constant at flags and changes by at most one elsewhere. Repair every flag and use $g_i=J_i-J_{i-1}$ elsewhere. Then $P_k=h_k$ and $G_k=h_k+J_k$. At each anchor $J_j\ge J_j^0\ge0$ and $G_j\ge L_j^0$, so every Surface comparison passes. Without flags, $L=J$ and the same path attains the gain bound. A grader or screen may further restrict the paths.

\Needspace{6\baselineskip}
\subsection{Exact Projection of the Admissible Paths}
\outlineentry{2}{\thesubsection. Exact Projection of the Admissible Paths}
\label{app:sharp}

For fixed $x=(V,D)$ and $\lambda$, a positive length $j$ wins at its own cap precisely on $[0,\rho_j)$ when $\rho_j>0$. Taking the supremum of $cj$ over this interval requires $G_j\ge\lceil j\rho_j\rceil$, even if $j\rho_j$ is integral. Together with $Q_j\ge0$ at every anchor and the step constraints, this characterizes $\mathcal H_\lambda(x)$. The path that repairs every position is feasible since $\rho_j\le1$.

\begin{proof}[Proof of Theorem~\ref{thm:sharp}]
Fix a length $k$. We claim that the attainable pairs $(P_k,Q_k)$ are exactly the integer points satisfying
\begin{equation}
 R_k\le p\le h_k,\qquad J_k\le q\le u_k,\qquad p+q\ge T_k .
 \label{eq:pairs}
\end{equation}
For necessity apply Section~\ref{sec:invert}. For sufficiency, extend the pair maximally on either side of $k$,
\[
 \begin{array}{c|cc}
 &P_j&Q_j\\ \hline
 j\le k&\min(h_j,p)&\min(u_j,q+u_k-u_j)\\
 j\ge k&p+h_j-h_k&q+u_j-u_k .
 \end{array}
\]
At $j=k$ both rows give $(p,q)$. At $j=0$ the first row gives the required origin since $q\ge J_k\ge-u_k$. Along this path $P$ changes by zero or one at flags and stays constant elsewhere. The minimum of the two integer functions of $u_j$ in the first row changes by at most one per unflagged position. Thus $Q$ has admissible steps too. Since the components change at disjoint positions, adding their increments constructs a single admissible signed path realizing both.

At any earlier anchor $j\le k$, $q\ge J_k$ gives $q+u_k-u_j\ge J_j^0\ge0$, so $Q_j\ge0$. Expanding the sum of the two minima as the minimum of four sums gives four constraints. Each follows from a different bound on the pair,
\[
 \begin{array}{rcll}
 h_j+u_j &\ge& L_j^0 &(\rho_j\le1\text{ for positive anchors}),\\
 p+u_j &\ge& L_j^0 &(p\ge R_k),\\
 h_j+q+u_k-u_j &\ge& L_j^0 &(q\ge J_k),\\
 p+q+u_k-u_j &\ge& L_j^0 &(p+q\ge T_k).
 \end{array}
\]
At an anchor $j\ge k$, $Q_j=q+u_j-u_k\ge J_j^0$ and $G_j=p+q+j-k\ge L_j^0$. This proves \eqref{eq:pairs}.

To attain both minima at $k$, first compare the two bounds. At each anchor $j$, $L_j^0\le h_j+J_j^0$ implies
\[
 L_j^0-\Delta_{jk}-[h_j-h_k]_+
 \le h_k+J_j^0-\Delta_{jk}\le h_k+J_k.
\]
Thus $T_k\le h_k+J_k$. The all-repair path gives $R_k\le h_k$ and $J_k\le u_k$. Taking $q=J_k$ and $p=\max\{R_k,T_k-J_k\}$ therefore satisfies \eqref{eq:pairs} and realizes both minima at this $k$ on one path. This path witnesses any violation of \eqref{eq:band}.
\end{proof}

\noindent \textbf{When the two implementations differ.}
The exact rule augments Algorithm~\ref{alg:select} with a running maximum $R_k$, initially zero and updated with $L_k^0-u_k$ at anchors, in $O(K)$ extra time. It maximizes $\uhat_k$ over \eqref{eq:band} with ties favoring shorter prefixes, retaining each Surface winner at its own cap and hence the same failure event. Both implementations give the same bound when $R_k=0$ throughout. At zero price the rules agree even with flags since $J_k\ge0$ implies $L_k\ge0$.

For strict inclusion take $K=3$, $w_k=k$, $\lambda=.4$, $V=(0,.6,.9,1.6)$ and flags at one and three. Repeating $V=(0,.4,.4,.4)$ with zero gains attains this cutoff for $r\ge1$. On the test record $W=(0,.2,.1,.4)$, so anchors one and three each require one repair. Although $T_2=J_2=0$, the first anchor forces a flagged repair, giving $R_2=L_2^+=1$. At $B=2,c=.1$, Select buys one call and the exact rule buys two, with forecasts $.5$ and $.7$. All replays use \eqref{eq:select}.

\noindent \textbf{The minimizing path may depend on the prefix.}
Take $K=2$, $\lambda=0$, $D=(1,0)$ and $V=(0,0,1)$. Only prefix two is a positive anchor. It requires $G_2\ge1$ and $Q_2\ge0$. Path $g=(0,1)$ minimizes $G_1$ at zero, while $(1,0)$ minimizes $Q_2$ at zero. No path attains both since $G_2=G_1+Q_2$. This is consistent with the simultaneous margin construction in Appendix~\ref{app:evalpolicy}.

\Needspace{10\baselineskip}
\section{Utility, Unequal Costs and Task Values}
\outlineentry{1}{\thesection. Utility, Unequal Costs and Task Values}
\label{app:utility}

\subsection{Forecast Error and the Cost of Protection}
\outlineentry{2}{\thesubsection. Forecast Error and the Cost of Protection}

Let $o$ maximize $U_k(c)$ for $k\le B$. Surface buys $a$ and Select buys $s^\star$. Set $\epsilon_B=\max_{k\le B}|V_k-G_k|$ and $\widehat U_k=V_k-ck$.

\begin{proposition}
For a finite cutoff $\widehat\lambda$, the regret of Select relative to the oracle satisfies, on every realization,
\[
 U_o(c)-U_{s^\star}(c)
 \le 2\epsilon_B+\widehat\lambda(w_o-w_a)
 \le 2\epsilon_B+\widehat\lambda w_B .
\]
\end{proposition}
\begin{proof}
Replacing each realized utility by its forecast costs at most $\epsilon_B$ per term. Since $a$ is eligible for Select, $\widehat U_{s^\star}\ge\widehat U_a$. Optimality of $a$ for the penalized objective gives $\widehat U_o-\widehat U_a\le\widehat\lambda(w_o-w_a)$. Combining gives the bound.
\end{proof}

A large penalty can deter a profitable purchase even with accurate forecasts, and a poor forecast can hide a useful eligible prefix. The error $\epsilon_B$ depends on unseen grades, so the bound cannot certify regret before purchase.

\subsection{Known Unequal Costs}
\outlineentry{2}{\thesubsection. Known Unequal Costs}

For costs $q_i>0$ known before purchase, set $C_k=\sum_{i\le k}q_i$, $C_0=0$. Varying costs require exchangeability of $(V,G,P,C)$ across batches beyond mere observability. With a fixed order across prices, a budget of $C_k$ makes $k$ the last affordable prefix. Replacing $ck$ by $cC_k$ in \eqref{eq:action} and \eqref{eq:select} gives realized utility $G_k-cC_k$ and the two thresholds
\[
 b_k(c)=\min_{j<k}\frac{V_k-V_j-c(C_k-C_j)}{w_k-w_j},\qquad
 \rho_k=\min_{j<k}\frac{W_k-W_j}{C_k-C_j}.
\]
Use $d_k=G_k/C_k$ when $G_k\ge P_k$ and zero otherwise. Strictly increasing $C_k$ preserves the comparisons in Lemma~\ref{thm:score}. At anchors, unit-valued answers give $G_k\ge\lceil C_k\rho_k\rceil$. The eligibility test becomes $L_k\ge cC_k$ and $J_k\ge0$.

\subsection{Unequal Task Values}
\outlineentry{2}{\thesubsection. Unequal Task Values}

For known values $v_i>0$, use $v_i g_i$ in $G,P$, assume $|V_i-V_{i-1}|\le v_i$ and include varying values in exchangeability. Use $C_k\rho_k$ without rounding at anchors and cumulative flagged and unflagged values for $h_k,u_k$. Initialize nonanchors at $-\sum_{i=1}^K v_i$. Each unit step becomes $v_i$, with zero margin change at flags. Although $\rho_k$ can exceed one, comparison with zero gives $C_k\rho_k\le W_k\le V_k\le\sum_{i=1}^k v_i$, so the proposed initialization remains valid at the origin.

These extensions preserve validity of the bounds and purchase rule. The sharp integer projection, converse and replays use unit costs and values. Costs revealed only after purchase and rankings that vary with price fall outside these extensions.

\subsection{A Linear Gain at Identical Joint Risk}
\outlineentry{2}{\thesubsection. A Linear Gain at Identical Joint Risk}
\label{app:gap}

We compare policies at a common ranking, forecast, sample and target, averaging over the random cutoff.

\begin{proposition}\label{prop:gap}
For every $K=8m$ with integer $m\ge1$, there is an exchangeable law with $n=19$, $\alpha=.05$, linear weights and no flags for which both policies have joint failure probability $.05$ and the following expected gain at the full cap,
\[
 \E\!\left[U_{k^\star(K,0)}(0)-U_{k_{\widehat\lambda}(K,0)}(0)\right]=19K/160 .
\]
\end{proposition}
\begin{proof}
Uniformly permute nineteen identical high records and one low record, using $w_k=k$ and a common forecast
\[
 V_k=G_k^{\rm high}=
 \begin{cases}
 k,&k\le4m,\\
 4m+\lfloor(k-4m)/2\rfloor,&k>4m,
 \end{cases}
 \qquad
 G_k^{\rm low}=
 \begin{cases}
 \lceil k/2\rceil,&k\le4m,\\
 2m,&k>4m .
 \end{cases}
\]
These paths use only zero and unit increments. Each high record scores zero because the forecast is exact. The low record scores $1/2$. Indeed at $\lambda=1/2$ the adjusted forecast $W_k$ equals $k/2$ through $4m$ and then alternates between $2m-1/2$ and $2m$. The positive anchors are exactly $1,\dots,4m$, all with $\rho_k=1/2$, so the low record passes every comparison. For any $0\le\lambda<1/2$ choose $B=2$ and $1/2<c<1-\lambda$. Two calls win and cost more than the one answer gained.

For a high holdout the low calibration record gives $\widehat\lambda=1/2$. At $B=K,c=0$, Surface buys $4m$ calls, the first maximizer of $W$. For $k>4m$ the last anchor gives the strongest constraint, so $L_k=J_k=2m-(k-4m)$. Hence $6m$ is the last eligible length. Its forecast $5m$ beats every shorter length. Select buys $6m$ calls and gains $m$ answers over Surface.

When the low record is held out, the cutoff is zero. Both policies then maximize the same forecast at the full cap and buy $K$ calls, so the difference vanishes. Only this holdout exceeds the cutoff, giving joint risk $1/20$ for each policy by Lemma~\ref{thm:score} and Proposition~\ref{thm:select}. The expectation over all twenty possible test records is therefore $19m/20=19K/160$.
\end{proof}

The gain here is linear in $K$. For any two prefixes at zero price the difference in realized utility is at most $K$ by the step constraint. The example therefore attains the largest possible order in $K$. The sign, however, can reverse.

\noindent \textbf{Both rules can always pass while Select earns less.}
Take $K=2$, $w_k=k$, no flags, $V=(0,3/4,1)$ and $G=(0,1,0)$ on every record. Since the first purchase covers all its winning prices and $b_2(0)=1/4$, each record scores $1/4$. For $r\ge1$ the cutoff is therefore $1/4$, and neither policy ever fails. At $B=2,c=0$, the penalized forecasts are $(0,1/2,1/2)$. Surface breaks the tie at one call. This anchor requires one repair and allows a subsequent regression, so $L_2=J_2=0$. Select takes both calls for a forecast improvement of $1/4$ but loses one correct answer relative to Surface. Call two undoes the repair.

These examples distinguish certification from the objective used to choose a purchase. Certification bounds gain relative to the two baselines. To compare two positive purchases one must also predict what the extra calls will do.

\subsection{Sharpness and Scope of the Statistical Converse}
\outlineentry{2}{\thesubsection. Sharpness and Scope of the Statistical Converse}
\label{app:limits}

\noindent \textbf{Sharpness without forecast dominance.}
Fix $1\le r\le n$ and $\tau=1/(2w_1)$. Consider a rule that buys one call only when
\[
 D\equiv0,\qquad \max_{1\le j\le K} V_j/w_j\le\tau,\qquad
 B\ge1,\qquad c=0,\qquad\widehat\lambda>\tau .
\]
It abstains otherwise. Using zero in \eqref{eq:exit} gives $\Sc\le\tau$ on any record meeting the forecast condition, since $d_j\ge0$. A failure therefore requires a test score at most $\tau$ and at least $r$ calibration scores above $\tau$. At most $N-r$ holdouts qualify.

For equality, take no flags and set $V_j=v$ for every $j>0$. Low records have $v=1/4$, $g_1=-1$ and all other increments zero. High records have $v=3/4$ and all gains zero. Both types score $v/w_1$ by \eqref{eq:score}. On a random permutation of $N-r$ low and $r$ high records, precisely the low holdouts fail. Each purchase is excluded since Surface passes everywhere.

Thus the smallest worst-case risk among policies making at least one excluded purchase at an attainable input is $1-r/N$. For $r=0$, the cutoff is infinite and a constant population of any offending record gives risk one. Consequently membership is necessary for uniform validity exactly when $\alpha<1-r/N$. For example, at $K=n=r=w_1=1$ and $\alpha=1/2$, the rule above is uniformly valid. On a low record with a high calibration record it earns forecast utility $1/4$ while \eqref{eq:band} permits only zero. Under forecast dominance, Theorem~\ref{thm:limit} instead forces membership for every $\alpha<1$.

\noindent \textbf{Independent batches.}
Let $F_\pi(z,\lambda)$ indicate any failure in the family in \eqref{eq:goal} on record $z$ at cutoff $\lambda$. Let $\Pi_{\rm out}$ consist of the deterministic policies in Theorem~\ref{thm:limit} making at least one excluded choice at an attainable cutoff. Dominance is optional.

\begin{proposition}[Sharp i.i.d.\ lower bound]\label{prop:iid}
For $P$ ranging over all admissible record distributions, we have
\[
 \inf_{\pi\in\Pi_{\rm out}}\ \sup_P\
 \E_{P^{\otimes N}} F_\pi(Z_N,\widehat\lambda)
 =\beta_{n,r}:=\max_{0\le p\le1}(1-p)\Pr\{\operatorname{Bin}(n,p)\ge r\}.
\]
Staying in $\FullSet$ at attainable inputs ensures uniform i.i.d.\ validity and is necessary exactly when $\alpha<\beta_{n,r}$.
\end{proposition}
\begin{proof}
Take the witness $z$ and cutoff $\lambda$ in Theorem~\ref{thm:limit}. If $r=0$ or $\Sc(z)=\lambda$, the constant law at $z$ gives risk one. Otherwise $\Sc(z)<\lambda$ and some record $h$ scores $\lambda$. Draw $h$ with probability $p$ and $z$ with probability $1-p$, independently in all roles. When the test record is $z$ and at least $r$ calibration records are $h$, the cutoff is exactly $\lambda$ since no score can exceed it. The rule sees the offending input. Maximizing this event probability gives the lower bound.

For $r\ge1$, use the rule above. Under any $P$, take $p=P\{\Sc>\tau\}$. Its necessary failure conditions have probability $(1-p)\Pr\{\operatorname{Bin}(n,p)\ge r\}$ by independence. Mixing the two types at an optimal high-record probability $p$ gives equality. For $r=0$ the lower bound is one, and always buying one at positive caps gives an excluded choice. Thus the infimum is attained and an excluded choice is compatible with validity for $\alpha\ge\beta_{n,r}$. The rank bound gives sufficiency.
\end{proof}

\noindent \textbf{Size of the gap.}
For $\alpha<1/4$, $r\le\lceil n/2\rceil$, so taking $p=1/2$ gives $\beta_{n,r}\ge1/4>\alpha$. For $r=1$, maximizing $y-y^{n+1}$ at $y=1-p=(n+1)^{-1/n}$ gives $\beta_{n,1}=n(n+1)^{-1-1/n}$. In particular, $\beta_{19,1}\approx .8114$. For fixed $\alpha$ and $p>\alpha$ the binomial tail tends to one. Letting $p$ decrease to $\alpha$ and using $\beta_{n,r}\le 1-r/N$ from the example gives $\beta_{n,r}\to1-\alpha$.

\subsection{Which Exceptions Matter with Atomless Scores?}
\outlineentry{2}{\thesubsection. Which Exceptions Matter with Atomless Scores?}
\label{app:continuous}

\noindent \textbf{Which event should be rare?}
Write $\mathcal P_0$ for all record laws with atomless score distribution. Retain the deterministic cutoff restriction and take $F_\pi(z,\lambda)$ jointly Borel measurable, including the union over prices. Define
\[
 E_\pi=\{F_\pi(Z_N,\widehat\lambda)=1,\ \Sc(Z_N)\le\widehat\lambda\}.
\]
This is a joint failure on a batch for which every Surface recommendation passes. Let $\Pi_0$ consist of policies with $P^{\otimes N}(E_\pi)>0$ for \emph{some} $P\in\mathcal P_0$. The restriction on scores matters. For $r\ge1$, modifying the rule in Appendix~\ref{app:limits} to buy only at the single cutoff $3/(4w_1)$ allows an excluded action yet leaves risk zero throughout $\mathcal P_0$.

\begin{proposition}[Atomless scores]\label{prop:continuous}
For this class of planners, the sharp worst-case risk under atomless scores is
\[
 \inf_{\pi\in\Pi_0}\ \sup_{P\in\mathcal P_0}\ \E_{P^{\otimes N}}F_\pi(Z_N,\widehat\lambda)=\beta_{n,r}.
\]
Thus for $\alpha<\beta_{n,r}$ uniform validity over $\mathcal P_0$ is equivalent to $E_\pi$ being null under every such i.i.d.\ law.
\end{proposition}
\begin{proof}
Fix $\pi\in\Pi_0$ and a witnessing law $P$. When $r=0$, condition $P$ on $F_\pi(Z,\infty)=1$. This preserves atomlessness and gives risk one. Suppose $r\ge1$. Independence and atomlessness exclude score ties almost surely. On $E_\pi$ one of the $n$ calibration records supplies the cutoff. A finite union over these records shows that for independent $z,h\sim P$ the set
\[
 A=\{(z,h):\Sc(z)<\Sc(h),\ F_\pi(z,\Sc(h))=1\}
\]
has positive product probability. Indeed, the union of the $n$ corresponding pair events covers $E_\pi$ up to ties.

For $0<\epsilon<1$ choose positive-mass sets $C,H$ with all scores in $C$ below those in $H$ and
\[
 (P_C\otimes P_H)(A)>1-\epsilon,\qquad P_C=P(\cdot\mid C),\quad P_H=P(\cdot\mid H).
\]
Indeed, some rational cut separates the two scores on a positive-mass part of $A$. Within this product region approximate that part, of mass $b$, by a finite disjoint union of rectangles to symmetric difference less than $\epsilon b/2$. This approximation follows from the monotone class theorem for the rectangle algebra. The union has mass greater than $b/2$, so its fraction outside $A$ is below $\epsilon$. Averaging therefore gives at least one such rectangle with the required error bound.

Now draw i.i.d.\ from $(1-p)P_C+pP_H\in\mathcal P_0$. Condition on the component labels, with test label $C$ and at least $r$ calibration labels $H$. The cutoff comes from $H$. Although its supplying record is selected by rank, each test and high-record pair before selection misses $A$ with probability at most $\epsilon$. By a union bound all these pairs belong to $A$ with probability at least $1-n\epsilon$. This ensures $E_\pi$ for whichever record supplies the cutoff. The supremum risk is therefore at least
\[
 (1-n\epsilon)(1-p)\Pr\{\operatorname{Bin}(n,p)\ge r\}.
\]
Let $\epsilon\downarrow0$ and maximize over $p$. For equality use the rule of Appendix~\ref{app:limits} and its two types, drawing $v$ uniformly in $(0,1/2)$ or $(1/2,1)$ respectively. Scores $v/w_1$ are atomless. Failure occurs exactly for a low test and at least $r$ high calibration records, attaining the upper bound there at the maximizing mixture. For $r=0$ always buying one at positive caps fails on all low records. If $E_\pi$ is always null, the only failures left are strict exceedances, so the rank bound suffices.
\end{proof}

\noindent \textbf{Even frequent excluded purchases can add zero risk.}
Take $K=2$, $w=(0,1,3)$ and $r\ge1$. Follow Surface except at $B=2,c=.1$ with no flags, $V=(0,v,v+.2)$, $.6<v<.7$ and $.4<\lambda<.5$. There, buy two instead of one. Forecast utility improves by $.1$. For every such input the path $g=(1,-1)$ witnesses exclusion. Its score is exactly $b_2(0)=.1$ and two calls fail. Conversely, if Surface passes everywhere then $g_1=1$ since otherwise the score is at least $v$. Failure of two calls now requires $g_2=-1$. Thus $E_\pi$ requires score $.1$ and is null under every law in $\mathcal P_0$. Yet the switch occurs with positive probability if $g=(0,0)$ and $v$ is a mixture of uniforms on $(.4,.5)$ and $(.6,.7)$ with positive weights, keeping the same forecast formula. Then $\Sc=v$ and Surface already fails on every switched batch. Since only zero and one are certified, this switch strictly beats $U^+$ from Section~\ref{sec:frequency}. The forecast contrast $V_2-V_1=.2$ is constant. Appendix~\ref{app:diffuse} explains why continuous individual forecasts and atomless scores alone cannot ensure the ordinary ceiling under atomless alternatives.

\subsection{What Follows from General Conformal Results?}
\outlineentry{2}{\thesubsection. What Follows from General Conformal Results?}
\label{app:connections}

\noindent \textbf{A nested family of decisions.}
Treat a length and its price as a single decision. For fixed $x=(V,D)$ write
\[
 \mathcal D_\lambda(x)=\{(0,c):c\ge0\}\ \cup\
 \{(k,c):1\le k\le K,\ c\ge0,\ \lambda<b_k(c)\},\qquad
 \mathcal A_z=\{(k,c):M_k(c)=0\}.
\]
Here $\mathcal A_z$ denotes safe decisions. By \eqref{eq:reachable} we identify $\mathcal D_\lambda(x)$ with the union of Surface decisions over all settings. It shrinks as $\lambda$ increases even though the selected length at a fixed setting can move from a repair to a regression. Lemma~\ref{thm:score} gives
\[
 \Sc(z)=\min\{\lambda\ge0:\mathcal D_\lambda(x)\subseteq\mathcal A_z\}.
\]
This is the inclusion score of \citet[Eq.~(4), Theorem~2.1]{bao2026disc} on the nonnegative parameter domain. The strict winner comparison ensures attainment. Once these sets are nested, binary CRC supplies the rank calibration. Theorem~\ref{thm:caps} concerns monotonicity of the joint loss for a given cap family. With missing caps its price shift can preserve a failure at a different price, so nesting of the same length--price pairs is unnecessary. The risk functional here is ordinary expectation throughout. \citet[Theorem~4.1]{feldman2026functionals} study which functionals allow direct calibration under mixtures.

\noindent \textbf{The exact loss closure.}
For each $z=(x,g)$ the loss envelope of $\mathcal D_\lambda(x)$ is $\ind\{\Sc(z)>\lambda\}$. Hence for $k\le B$,
\[
 k\in\FullSet(B,c)\quad\Longleftrightarrow\quad
 M_k(c)\le\ind\{\Sc(x,g)>\lambda\}\quad\text{for all admissible }g.
\]
This is precisely the binary loss closure of \citet[Eq.~(2.5), Theorem~2.1]{bai2026closure}, restricted to the queried price and cap. Its sufficiency is immediate. The path calculation in Theorem~\ref{thm:sharp} eliminates the quantifier over $g$. The formula for $J_k$ uses the familiar supremum of cones from Lipschitz extension \citep{mcshane1934extension}. Here the values at anchors are lower bounds, so the envelope may exceed a specified value even there. Propagating the two bounds separately misses the persistent flagged repairs measured by $R_k$. The integer projection shows precisely how much they add.

\noindent \textbf{From the leave-one-out test to a numerical gap.}
For a pool $S$ of size $N$, let $\lambda_{-i}$ omit occurrence $i$. Apply \citet[Lemma~3.1]{bai2026closure} to the symmetric controller that returns the cutoff, with loss $F_\pi$. Permuting gives
\[
 \sup_{\text{exchangeable laws}}\Pr\{\text{joint failure}\}
 =\sup_{S}\frac1N\sum_{i=1}^N F_\pi(z_i,\lambda_{-i}).
\]
Part 1 of Theorem~\ref{thm:limit} follows by specializing the test to cutoff-based policies. A single excluded choice prescribes the failure on $N-r$ identical holdouts of one two-type multiset. The construction works for any fixed scalar score and binary failure criterion with these inputs. Changing one cutoff value can affect many calibration samples, whereas \citet[Eq.~(3.13)]{bai2026closure} count repetitions when changing an action at a single calibration multiset. Part 2 uses access to cap $a$ for every positive winner $a$ to force the other $r$ failures. The i.i.d.\ result instead requires optimizing over product laws. A representation by some conformal score \citep[Theorem~3]{tibshirani2026testing} need not preserve this fixed cutoff.

\noindent \textbf{Why the policy class matters.}
First, give the planner all records and take $1\le r<n$. Buy one only if $B\ge1$, $c=0$, $V\equiv0$, $D\equiv0$ and \emph{all} calibration scores are positive. Otherwise abstain. Such a test record scores zero and can have $g_1=-1$. Only the unique zero-score holdout can fail, so risk is at most $1/N\le\alpha$. The cutoff cannot distinguish all positive scores from $r$ equal positive scores and $n-r$ zeros. Second, toss one independent coin with success probability $\alpha$ for the whole family. On success buy one at $B\ge1,c=0$ with no flags, and abstain otherwise. Joint risk is at most $\alpha$, yet a zero-forecast record losing its first answer witnesses an excluded purchase. Neither example requires forecast dominance.

\subsection{The Exact Choice Set with Three Consecutive Ranks}
\outlineentry{2}{\thesubsection. The Exact Choice Set with Three Consecutive Ranks}
\label{app:three}

Let $S_{[j]}$ denote the $j$th largest calibration score, counting each tied score separately, and define
\[
 a=S_{[r]},\qquad b=S_{[r+1]},\qquad d=S_{[r+2]} .
\]
Surface still uses $a$. In this subsection the planner is deterministic and observes $x,B,c$ and either $(a,b)$ or $(a,b,d)$, with no further calibration information. Forecast dominance means the inequality in Theorem~\ref{thm:limit} at every attainable input relative to Surface at $a$. For a planner that observes all three scores, define the following set of outcome paths
\begin{equation}
 \mathcal H^\dagger(x)=
 \begin{cases}
 \{g:\Sc(x,g)\le d\ \text{or}\ \Sc(x,g)=a\},&a=b>d,\\
 \mathcal H_a(x),&\text{otherwise}.
 \end{cases}
 \label{eq:three}
\end{equation}
Write $\mathcal I^\dagger(B,c)$ for the purchases passing on all these paths, applying exactly the same test as in \eqref{eq:exactset}.

\begin{theorem}[Two versus three scores]\label{thm:three}
Suppose $r\ge1$ and $n>2r+1$. Among forecast-dominating planners, uniform validity under exchangeability is equivalent to choosing in $\FullSet$ for $(a,b)$ and in $\mathcal I^\dagger$ for $(a,b,d)$ at every attainable input. In each case the forecast maximizer over the stated set is uniformly valid and pointwise optimal in this class.
\end{theorem}
\begin{proof}
Fix an augmented multiset of $N$ records. For validity the number of failing holdouts must be at most $r$, by the leave-one-out test in Appendix~\ref{app:connections}. If the pooled $(r+1)$st largest score is $s$, Surface fails precisely on holdouts with score strictly above $s$. By Theorem~\ref{thm:limit}'s cap argument every forecast-dominating planner must also fail there.

\emph{Sufficiency.} A planner choosing in $\FullSet$ can add no failures. For $\mathcal I^\dagger$, any additional failure must occur with $a=b>d$ and test score $t$ strictly in $(d,a)$. Exactly $r+1$ calibration scores exceed $t$, and every other calibration score is smaller. Thus this holdout is the unique record at pooled rank $r+2$. Moreover $s=a$ and the pooled scores at ranks $r,r+1$ tie. At most $r-1$ records score strictly above $s$. Hence one extra failure fits within the budget across all caps and prices.

\emph{Necessity.} Suppose an excluded purchase fails on record $z$ with score $t$ in the required path set for the observed summary. A copy of any reported score can be supplied by repeating a record that realizes it. In the two-score case we may complete the third value by any attainable $d\le b$, since the planner observes only the first two reported values.

If $t=a$, use $r+1$ copies of $z$, one record scoring $b$ and $N-r-2$ scoring $d$. Each copy of $z$ sees the offending summary when held out. If $t<a$ and $a>b$, take $r$ records scoring $a$, one scoring $b$, $N-r-2$ scoring $d$ and one $z$. The $r$ highest records must fail and $z$ adds one more. Both constructions therefore produce more than $r$ failing holdouts.

It remains to consider $t<a=b$. With three scores observed, exclusion from $\mathcal I^\dagger$ supplies a witness with $t\le d$. With two scores observed, set $d=a$. Use $r+1$ records scoring $a$, one scoring $d$ and $N-r-2$ copies of $z$. Each copy sees the offending summary, and $N-r-2>r$. In every case uniformly permuting the multiset contradicts validity. Both sets contain the Surface choice, so their forecast maximizers are optimal among the admissible planners.
\end{proof}

\noindent \textbf{Both endpoints matter.}
The proof requires the open interval $(d,a)$. A failure at $a$ can repeat on $r+1$ holdouts. A failure at $d$ can repeat on $N-r-2$ holdouts. For example, with $K=1,w_1=1$, no flags, $a=b=.75,d=.25$ and $c=0$, take $V_1$ equal to either endpoint and $g_1=-1$. Buying one improves the forecast but fails at precisely that endpoint score.

\noindent \textbf{Dropping the sample-size condition.}
At $K=1,n=3,r=1$ follow Surface except at $B=1,c=0$ with $0<V_1/w_1<a=b=d$, when we buy one. This dominates and can violate $\mathcal I^\dagger$ (take no flags and $g_1=-1$). Any additional failure has test score at most $V_1/w_1<a$. It requires the other three scores tied at the maximum. No strict exceedance is then possible, and only one holdout can add a failure. The rule therefore remains valid at the original risk level $1/4$.

\subsection{Computing the Additional Purchases}
\outlineentry{2}{\thesubsection. Computing the Additional Purchases}
\label{app:threecompute}

\noindent \textbf{A strict improvement without another calibration batch.}
Take $K=w_1=1$, no flag, $a=b=3/4$ and $d=1/4$. These scores are attainable using zero gains and forecasts equal to the desired scores. For a test forecast $V_1=1/2$, the possible scores are $0$ for a repair and $1/2$ for either other outcome. The ordinary set $\FullSet$ requires abstention at $B=1,c=0$, since a regression scores $1/2\le a$. The set $\mathcal I^\dagger$ permits buying one. Only a repair has score at most $d$ and no path has score $a$. Thus the optimal forecast increases from zero to $1/2$ at this input. A realized regression is possible. The guarantee comes from averaging over holdouts. Given the three reported scores, the chosen purchase can fail with probability one.

\noindent \textbf{Why simply reducing the cutoff can fail.}
With $V_1=3/4$, a regression scores $a$. Using just $\mathcal H_d$ still suggests buying one, while $\mathcal H^\dagger$ rules it out. Taking $r+1$ copies of this regressing record and another record scoring $a$, with all remaining records scoring $d$, makes at least $r+1$ holdouts fail for the rule that switches to the forecast maximizer over $\mathcal H_d$ whenever $a=b>d$. If $V_1=1/4$ instead, a regression scores $d$, so the lower endpoint must be included too.

\noindent \textbf{A direct calculation.}
Only $a=b>d$ needs additional work. Theorem~\ref{thm:sharp} gives both minima on $\mathcal H_d$. For the equality constraint $\Sc=a$, let $s_i(p,q)$ denote $[b_i(d_i)]_+$ evaluated at $P_i=p$, $Q_i=q$ and $G_i=p+q$. In particular $d_i=0$ for $q<0$ and $d_i=(p+q)/i$ otherwise. The following layered graph tracks both the running gains and equality at $a$.
\begin{enumerate}
 \item Start at $(0,0,0)$ at length zero. At length $i$ the state is $(p,q,e)$, where $e$ indicates whether any local score so far equals $a$. At a flag, add zero or one to $p$. At another position add $-1,0$ or $1$ to $q$. Leave the other coordinate unchanged.
 \item For each candidate new pair discard transitions with $s_i(p,q)>a$ and set $e$ to one if $s_i(p,q)=a$. Otherwise keep its previous value. Keep only states connected to the origin by a sequence of retained transitions.
 \item At length $K$ mark reachable states with $e=1$. Traverse the graph backwards and mark each reachable state with a marked successor. At every length $k$, take the minima of $p+q$ and $q$ over its marked states, using $+\infty$ for an empty set.
\end{enumerate}
The forward pass tracks the score bound and equality. Backward marking is equivalent to the existence of a continuation with final score $a$. The marked states at $k$ therefore project exactly the paths scoring $a$. Taking coordinatewise minima with the two bounds for $\mathcal H_d$ gives the minima over the union in \eqref{eq:three}. Apply the same two feasibility tests as in \eqref{eq:band}.

There are $O(i^2)$ states at length $i$, each with at most three outgoing transitions. Precompute $b_i(c)$ for $c=0,1/i,\ldots,1$ in $O(i^2)$ time using \eqref{eq:exit}. The full graph takes $O(K^3)$ time and storage, once for all settings. If $\max_{i>0} V_i/w_i<a$, no path scores $a$ by comparison with zero in \eqref{eq:exit}, so Theorem~\ref{thm:sharp} at $d$ suffices to compute the feasible set.

\noindent \textbf{Relation to replay.}
Our main replay uses only $a$ and sets $r=1$. Appendix~\ref{app:price} reports a unique maximum in every pooled group. An additional failure from \eqref{eq:three} would require a pooled tie for first place. A tie within calibration alone can still occur if the unique maximum is held out. We make no empirical utility claim for the three-score rule.

\subsection{Sharp Bounds for Any Fixed Collection of Ranks}
\outlineentry{2}{\thesubsection. Sharp Bounds for Any Fixed Collection of Ranks}
\label{app:ranks}

What remains when there are no ties? The answer depends on how many different samples produce the same reported scores. Fix ranks $1\le l_1<\cdots<l_m\le n$ before calibration, with $l_q=r\ge1$. Write $L=(l_1,\ldots,l_m)$, $l_{m+1}=N$ and
\[
 Y=(S_{[l_1]},\ldots,S_{[l_m]}),\qquad a=Y_q.
\]
The deterministic planner receives $(x,Y,B,c)$. Write $F_\pi(z,Y)$ for its jointly Borel measurable indicator of failure somewhere, and $E_\pi=\{F_\pi(Z_N,Y)=1,\ \Sc(Z_N)\le a\}$. We consider two classes of exceptions.
\begin{itemize}
 \item $\Pi_{\rm out}(L)$ consists of planners for which some attainable $Y$ and some record $z$ satisfy $F_\pi(z,Y)=1$ and $\Sc(z)\le a$. Equivalently, at some attainable input the planner chooses a length outside the set $\FullSet$ certified by $a$.
 \item $\Pi_0(L)$ requires $E_\pi$ to have positive probability under some i.i.d.\ law with atomless scores, as in Proposition~\ref{prop:continuous}. We use $\Pi_{\rm dom}(L)$ to denote the class of planners satisfying forecast dominance at every attainable input.
\end{itemize}
For a planner class $\mathcal C$ and a family $\mathcal P$ of joint laws, define the minimax failure probability by
\[
 R(\mathcal C,\mathcal P)=\inf_{\pi\in\mathcal C}\sup_{Q\in\mathcal P}\E_Q F_\pi(Z_N,Y).
\]
Write $\mathsf X,\mathsf I,\mathsf I_0$ for exchangeable, i.i.d.\ and atomless-score i.i.d.\ laws. In particular, $\mathsf I_0=\{P^{\otimes N}:P\in\mathcal P_0\}$.

\noindent \textbf{Two constants determined by the ranks.}
Index a possible test position by $q\le j\le m$, placing its score between $Y_j$ and $Y_{j+1}$, with $Y_{m+1}=-\infty$. The resulting order of the $m+1$ labels, from highest score to lowest, is
\[
 1,\ldots,j,\ \star,\ j+1,\ldots,m .
\]
Draw $n$ labels independently with probabilities $p=(p_1,\ldots,p_m,p_\star)$. Let $A_j$ be the event that, after sorting these labels in this order, position $l_i$ carries label $i$ for every $i=1,\ldots,m$. Thus $A_j$ depends only on multinomial counts. Put
\begin{equation}
 D_L=\min_{q\le j\le m}\frac{l_{j+1}-l_j}{N},
 \qquad
 C_L=\min_{q\le j\le m}\max_{p\in\Delta_m}p_\star\Pr_p(A_j),
 \label{eq:rankcost}
\end{equation}
where $\Delta_m$ is the probability simplex on these $m+1$ labels. The maxima exist by continuity. Every $A_j$ is possible, for example by assigning positions $l_{i-1}+1$ through $l_i$ to $i$ with $l_0=0$ and any remainder to $m$. Hence $C_L>0$.

\begin{theorem}[Risk as a function of the retained ranks]\label{thm:ranks}
For each set $L$ of retained calibration ranks,
\begin{align*}
 R(\Pi_{\rm out}(L),\mathsf X)&=D_L,\\
 R(\Pi_{\rm out}(L),\mathsf I)=R(\Pi_0(L),\mathsf I_0)&=C_L,\\
 R(\Pi_0(L)\cap\Pi_{\rm dom}(L),\mathsf I_0)&=r/N+C_L .
\end{align*}
A deterministic planner attains the infimum in each of these four minimax problems.
\end{theorem}

The first two lines measure the least possible worst-case risk of a planner making the specified kind of exception. Such a planner can abstain elsewhere. The last line requires preserving Surface's forecast utility. In particular, at $\alpha=r/N$, even retaining every calibration score cannot permit positive-probability additional failures under atomless i.i.d.\ sampling with forecast dominance. Theorem~\ref{thm:three} explains how ties change this conclusion under exchangeability.

\subsection{Proof of Theorem~\ref{thm:ranks}}
\outlineentry{2}{\thesubsection. Proof of the Rank Bounds}
\label{app:rankproof}

\begin{proof}
\emph{Pointwise exception.}
Fix a witness $(z,y)$ with $F_\pi(z,y)=1$ and $t=\Sc(z)\le y_q$. For each reported value $y_i$ take a record $h_i$ with this score. Use the largest $j$ with $y_j\ge t$, so $j\ge q$ even if $t$ ties several reported values. The ordered labels above then map to nonincreasing scores via $i\mapsto h_i$ and $\star\mapsto z$, even if some values coincide.

For exchangeability, take an augmented list with $l_j$ entries before a block of $l_{j+1}-l_j$ copies of $z$, and $N-l_{j+1}$ entries after it. Fill the first segment in descending order to realize $(y_i)_{i\le j}$ at positions $l_i$, and the last segment to realize $(y_i)_{i>j}$ at positions $l_i+1$. This is possible by repeating the corresponding $h_i$ between specified positions. Deleting any copy in the block gives the same summary $y$. A uniform permutation therefore yields risk at least $D_L$.

For i.i.d.\ sampling, draw labels with probabilities $p$ and return their assigned records. A test label $\star$ and calibration event $A_j$ force the same offending input. Thus the risk is at least $p_\star\Pr_p(A_j)$. Maximize over $p$. This argument allows atoms and requires only that sorting labels yields the correct score values at all the reported order statistics.

\emph{Positive-probability exception with atomless scores.}
Let $P$ witness membership in $\Pi_0(L)$. With probability one all scores are distinct. For some $j\ge q$, the event $E_\pi$ occurs with positive probability and the test score lies strictly between the $j$th and $(j+1)$st reported scores. Each report comes from a distinct calibration record. Taking the finite union over ordered choices of $m$ indices shows that the following set of ordered records has positive $P^{\otimes(m+1)}$ measure.
\[
 A=\{(z,h_1,\ldots,h_m):\text{scores follow the strict label order for }j,\
 F_\pi(z,(\Sc(h_i))_{i=1}^m)=1\}.
\]
Separate successive scores by rational cuts on a positive-mass subset. Applying the rectangle argument in Proposition~\ref{prop:continuous} in $m+1$ coordinates gives a product of positive-mass sets in this order on which $A$ has relative probability at least $1-\epsilon$. Draw a label, then sample from $P$ restricted to its set. This mixture retains atomless scores.

Conditional on the labels with test label $\star$ and $A_j$ true, there are at most $n^m$ possible tuples of calibration indices supplying the reports. For each fixed tuple with the required labels, conditioning on the labels alone leaves independent draws in the rectangle, so the conditional probability of missing $A$ is at most $\epsilon$. A union bound before selecting by rank gives
\[
 \Pr(E_\pi)\ \ge\ (1-n^m\epsilon)p_\star\Pr_p(A_j).
\]
Let $\epsilon\downarrow0$ at fixed $n,m$ and maximize over $p$. If forecast dominance holds, every strict score exceedance forces a failure by the cap argument in Theorem~\ref{thm:limit}. This event is disjoint from $E_\pi$ and has probability exactly $r/N$ for every atomless mixture.

\emph{Matching policies.}
For the desired minimizing $j$ choose disjoint open intervals $I_1,\ldots,I_m,I_\star$ inside $(0,1/w_1)$ in the prescribed descending order. The planner switches to a single call at $B\ge1,c=0$ precisely when
\[
 D\equiv0,\qquad V_1/w_1\in I_\star,\qquad
 \max_{k>0}V_k/w_k=V_1/w_1,\qquad Y_i\in I_i\quad(1\le i\le m).
\]
Otherwise abstain, or follow Surface for the forecast-dominating version. On a switch, $V_1>0$ and $a>V_1/w_1$, so Surface abstains and the switch improves forecast utility. A switch failure requires $g_1=-1$, giving $\Sc=V_1/w_1$ by evaluating the first term of \eqref{eq:score} and bounding each of its remaining terms by comparison with the empty prefix.

Its pooled rank lies between $l_j+1$ and $l_{j+1}$, so the abstaining version has exchangeable risk at most $(l_{j+1}-l_j)/N$. For any i.i.d.\ law, partition the score line into ordered cells containing the respective intervals, one per cell. Sorting scores then mapping to cells preserves every ranked label. A switch failure therefore requires a test label $\star$ and $A_j$, with $p$ the cell masses. This gives the upper bound $C_L$ for the minimizing $j$, plus at most $r/N$ for the dominant version.

Finally draw $u$ uniformly within each selected interval, set $V_k=w_1u$ for all $k>0$, take no flags and set $g_1=-1$ with later increments zero. Then $\Sc=u$. Mixing with the maximizing weights yields atomless scores and a switch failure exactly on the label event. This gives positive probability to the exception and establishes membership in both classes.
\end{proof}

\subsection{Closed Forms and the Cost of a Randomized Exception}
\outlineentry{2}{\thesubsection. Closed Forms and the Cost of a Randomized Exception}
\label{app:rankexamples}

\noindent \textbf{One reported score.}
For $L=(r)$, the event $A_1$ requires at least $r$ calibration labels of type one. Thus $C_L=\beta_{n,r}$ and $D_L=1-r/N$. For forecast dominance with atomless scores the sharp value becomes $r/N+\beta_{n,r}$. Indeed, with no ties Surface uses exactly $r/N$ of the risk budget under every i.i.d.\ law, and every additional failure is disjoint from these failures.

\noindent \textbf{Retaining the largest $m$ scores.}
Take $L=(1,\ldots,m)$ with $1\le r<m\le n$. For $r\le j<m$ each of the first $m-1$ labels must occur exactly once among the calibration draws. No $\star$ can occur there because it precedes label $m$. All remaining $N-m$ draws must carry label $m$. The joint probability of $A_j$ and a test label $\star$ is therefore
\[
 \frac{n!}{(N-m)!}\ p_\star\left(\prod_{i=1}^{m-1}p_i\right)p_m^{N-m}.
\]
Its maximum occurs at $p_\star=p_1=\cdots=p_{m-1}=1/N$, $p_m=(N-m)/N$, by weighted arithmetic--geometric mean. For $j=m$ these counts suffice but are no longer necessary, since $\star$ may also occur below position $m$. Its maximum cannot be smaller. The minimization has at least one $j<m$ precisely because $r<m$. Therefore
\begin{equation}
 D_L=\frac1N,\qquad
 C_L=\frac{n!}{(N-m)!}\frac{(N-m)^{N-m}}{N^N}.
 \label{eq:topm}
\end{equation}
At $m=n$ this gives $n!/N^N$. The classical configuration probability $N!/N^N$ for observing each of $N$ equiprobable labels once also appears in \citet[Sec.~4]{vovk2025randomness}. Here one specified label must be the test, contributing a further factor $1/N$. With fixed $m\ge2$ and growing $N$, $NC_L\to e^{-m}$, since $n!/(N-m)!$ has $m-1$ factors and $(1-m/N)^{N-m}\to e^{-m}$. If we retain just the largest calibration score, the corresponding value $\beta_{n,1}$ instead converges to one.

\noindent \textbf{Endpoint $r=m$.}
Only $j=m$ is available. Put $b=N-m$. After one copy each of $1,\ldots,m-1$, the remaining $b$ calibration draws can be $m$ or $\star$, with at least one $m$. Thus the factor $p_m^b$ in the product above becomes $(p_m+p_\star)^b-p_\star^b$. Optimizing $p_\star/(p_m+p_\star)$ first gives $\beta_{b,1}$, then weighted AM--GM gives
$C_L=\frac{n!}{b!}N^{1-m}((b+1)/N)^{b+1}\beta_{b,1}$ and $D_L=b/N$ by the single gap. This expression covers the single retained score at $m=1$ and reduces to \eqref{eq:topm} at $m=n$.

\noindent \textbf{Forecast dominance under exchangeability.}
Still take $r=1$ and now $n\ge4$. With only the maximum, an excluded purchase forces risk one by Theorem~\ref{thm:limit}. With the two highest scores, Theorem~\ref{thm:three}'s necessity argument forces at least two failing holdouts on some multiset. The dominant switching rule in Appendix~\ref{app:rankproof} at $j=1$ gives at most one switch failure in addition to at most one strict exceedance. With three or more scores the forecast maximizer in Theorem~\ref{thm:three} permits an exception by Appendix~\ref{app:threecompute} and has risk at most $1/N$. Distinct scores give the matching lower bound.

\begin{center}
\small
\begin{tabular}{@{}lrrrr@{}}
\toprule
&\multicolumn{2}{c}{Exchangeable, pointwise exception}&\multicolumn{2}{c}{Atomless i.i.d., positive $\Pr(E_\pi)$}\\
\cmidrule(lr){2-3}\cmidrule(lr){4-5}
Scores retained&Unrestricted&Dominant&Unrestricted&Dominant\\
\midrule
Largest only &95\%&100\%&81.1425\%&86.1425\%\\
Largest two  &5\%&10\%&.7129\%&5.7129\%\\
Largest three&5\%&5\%&.2698\%&5.2698\%\\
\bottomrule
\end{tabular}
\end{center}
\noindent These are analytic minima of worst-case risk at $n=19,r=1$. The exception classes in the two column groups differ. In particular, switching only at a tie cannot qualify for the last two columns. Each entry optimizes over planners separately.

\noindent \textbf{Randomization.}
Take a jointly measurable policy with an independent seed shared across settings and dominance for every seed. Conditional on $(z,Y)$ write $f(z,Y)$ for its probability of joint failure over the seed. Call $\eta$ the supremum over $P\in\mathcal P_0$ of the essential supremum of $f(Z_N,Y)\ind\{\Sc(Z_N)\le a\}$ under $P^{\otimes N}$. At prescribed $\eta\in[0,1]$ the smallest worst-case risk over $\mathsf I_0$ is exactly $r/N+\eta C_L$. Indeed, for $0<u<\eta$ apply the rectangle proof to the event $f>u$ on covered records. This gives an additional contribution of at least $uC_L$ in the supremum. Send $u$ up to $\eta$. For equality, run the dominant matching rule with probability $\eta$ and Surface otherwise. At level $\alpha$ the largest $\eta$ is $\min\{1,(\alpha-r/N)/C_L\}$.

\subsection{A Full Calibration Multiset with Arbitrary Ties}
\outlineentry{2}{\thesubsection. A Full Calibration Multiset with Arbitrary Ties}
\label{app:pool}

\noindent \textbf{Scope of Theorem~\ref{thm:frequency}.}
Fix $1\le r\le n$. Symmetry means invariance to permutations of the $n$ calibration records. The statement asks whether \emph{some} uniformly valid, forecast-dominating planner can make a specified purchase at one input. It holds for any admissible flags, discrete forecasts and dependent records under exchangeability. In the proof, $C\cup\{z\}$ adds one occurrence even when $z$ is already present. We count identical graded records, not merely equal scores.

\noindent \textbf{The joint constraint across inputs.}
For a multiset $S$ of size $N$ let $b(S)$ count its scores strictly above its $(r+1)$st largest. For a distinct record $z=(x,g)$ in $S$, let $m_S(z)$ count its copies and let $f(S-z,z)$ be the probability of joint failure over a uniform order of the remaining records and an independent seed shared across settings. Under dominance for every order and seed, validity is equivalent to the following condition on every pool of $N$ records.
\[
 \sum_{\substack{z\ \mathrm{distinct\ in}\ S\\\Sc(z)\le\widehat\lambda(S-z)}}
 m_S(z) f(S-z,z)\ \le\ r-b(S)\qquad\text{for every }S .
\]
Indeed, dominance forces failure on the $b(S)$ strict exceedances. Each other record contributes its multiplicity times its conditional failure probability. Uniform permutation of $S$ proves necessity. Averaging over the pooled multiset proves sufficiency, as in Appendix~\ref{app:connections}. This also gives the local allowance $(r-b_z)/m_z$ for the probability of a covered failure at a fixed $(C,x,g)$. It is attainable up to one by changing Surface only at $(C,x)$ if all the resulting pathwise constraints there hold. At that input the whole menu can change together, since each pool $C\cup\{z\}$ tests just one possible $g$ at that input. For deterministic symmetric planners averaging over order and seed has no effect, giving precisely \eqref{eq:pool}.

\noindent \textbf{Computing the individually attainable purchases.}
Let $a=S_{[r]}$, $b=S_{[r+1]}$ in $C$, using $b=-\infty$ when $r=n$. Write $h$ for the number of calibration scores strictly above $a$. For a covered path with $t=\Sc(x,g)$ there are just two cases.
\begin{itemize}
\item If $t<a$ and $b<a$, the top $r$ calibration scores exhaust the failure budget. The purchase must pass.
\item If $t=a$ or $b=a$, the pooled $(r+1)$st score is $a$. Now $b_z=h$. Only records with at least $r-h$ identical copies already in $C$ must be checked, as the held-out record itself contributes one to the multiplicity $m_z$.
\end{itemize}
Hence one scan for duplicates and, when needed, the projection for $\Sc<a$ suffice. For $a>0$ this strict set equals $\mathcal H_{a-\epsilon}(x)$ for all sufficiently small positive $\epsilon$ because there are finitely many paths. Compute it without tuning $\epsilon$. Use the origin and all $j$ with $\rho_j(a)\ge0$, imposing $L_j^0=\lfloor j\rho_j(a)\rfloor+1$ and nonnegative margin there. Each slope in \eqref{eq:inverse} strictly increases as the penalty decreases, giving these one-sided limits. For $a=0$ the strict set is empty. In particular at $r=1$ a unique calibration maximum forces the ordinary closure if no feasible path hits that maximum. With flags, the best forecast in this closure uses \eqref{eq:band}, which can certify a higher forecast than the rule used in our experiments at positive prices.

\noindent \textbf{Checking equality on the replay grid.}
For $\widehat\lambda=a>0$ a feasible test path can score exactly $a$ only if some $\rho_i(a)\ge0$ has $i\rho_i(a)$ integral. Otherwise the strict and weak path sets coincide by the preceding calculation. This is an input-only test. In Appendix~\ref{app:case}, write forecasts in millionths, so the penalty in these units is $5381567/4472$ in lowest terms. A tie $W_i=W_j$ would require $4472$ to divide $w_i-w_j$. The only possible pair is $(20,0)$ and even a tie there cannot give $\rho_{20}=0$, since $W_{16}>0$. The only positive anchor is $16$, with $16\rho_{16}\in(0,1)$. Hence no feasible path can hit this cutoff. Theorem~\ref{thm:frequency} therefore gives the ordinary ceiling on this input if the calibration maximum is unique. The unique maxima reported for the main replay horizon do not certify uniqueness for the distinct horizon used in this fractional calculation.

\noindent \textbf{Why local optima can conflict.}
Take $r=1$, $n\ge2$, linear weights and no flags. Pool two distinct records with $K=2$, $V_1=.5$, $V_2=.3$ or $.4$, and $g=(-1,0)$. Fill the other $N-2$ positions with zero forecasts and zero gains. Both high records score $.5$. Holding either out, buying one at $(1,0)$ beats abstention. Every failing path for that purchase scores $.5$ and has multiplicity one in its augmented pool, since the held-out forecast is absent from calibration. Each change separately passes \eqref{eq:pool}. Combining them causes two holdouts to fail, exceeding the budget of one.

\subsection{Frequency of Improvement under Any i.i.d.\ Law}
\outlineentry{2}{\thesubsection. Frequency of Improvement under Any i.i.d. Law}
\label{app:frequency}

\noindent \textbf{Same inputs, different outcomes.}
Let $C$ now denote the ordered $n$ calibration records and $a=a(C)$ their cutoff. Write $F_\pi(C,x,g)$ for the indicator of joint failure. We allow an independent seed shared across settings and require dominance for every seed. All events are assumed Borel, with seed probabilities implicit. The alternative laws preserve the marginal of $X=(V,D)$ but may change the conditional law of any admissible signed path. Both can have atoms.

For fixed test input $x$, define the probability that a \emph{single} witness exposes an extra failure as calibration varies,
\[
 b_P(x,g)=\Pr_{C\sim P^{\otimes n}}\{\Sc(x,g)\le a(C),\ F_\pi(C,x,g)=1\},
 \qquad A_P=\mathbb E_{P_X}\max_g b_P(X,g).
\]
For each $x$ take a maximizing path, breaking ties by a fixed order. This is a measurable selection from a finite set. Call the resulting record law $H$ and write $Q_e=(1-e)P+eH$. With $R_\pi(Q)$ denoting joint failure probability under $Q^{\otimes N}$,
\begin{equation}
 R_\pi(Q_e)-R_{\rm Surface}(Q_e)\ge e(1-e)^n A_P,\qquad
 A_P\ge\max\left\{\max_{1\le k\le B} q_k,\
 \frac{\Pr_{P^{\otimes N}}\{\exists (B',c'):\pi(B',c')\notin\FullSet(B',c')\}}{K(K+5)/2}\right\},
 \label{eq:jointfreq}
\end{equation}
where $q_k$ is the probability of buying $k$ outside $\FullSet(B,c)$ at the fixed setting. In particular $\max_k q_k\ge p$ in \eqref{eq:frequency}.

\noindent \textbf{Proof.}
Independently use $H$ with probability $e$ in each role. If only the test draw uses $H$, the probability of a covered failure conditional on that event is $A_P$. Strict exceedances, which have probability $R_{\rm Surface}(Q_e)$, also force joint failure by dominance. For the second inequality, fix $k,c$. Among all paths failing $k$ take the lowest scoring one whenever available. It depends on $x,k,c$ alone. Whenever the purchase is excluded, this path is covered, giving the bound on $q_k$. For varying settings group excluded purchases by $k$ and $\min\{k+1,\lceil ck\rceil\}$. These determine the failure predicate because $G_k$ is integral and at most $k$. Each group uses one witness per $x$. A union bound over $\sum_{k=1}^K(k+2)$ groups gives the result. At one setting the probability of any improvement is at most $B A_P$. We make no sharpness claim for the union factors.

\noindent \textbf{Exactly how ties enter.}
With $S$ a pool of $N$ i.i.d.\ records from $Q$, $\delta_r(Q)=\mathbb E[r-b(S)]/N$. This equals $r/N-R_{\rm Surface}(Q)$. Taking $e=1/N$ gives \eqref{eq:frequency}. Ties at the pooled cutoff can absorb all of the additional risk of switching.

\noindent \textbf{Sharpness with flags.}
Take $K=2$, $w_i=i$, $V_1=v$, $V_2=v+u$ with independent uniforms on $(.6,.7)$ and $(.2,.3)$. Fix $D=(1,0)$ or $(0,0)$. Under $P$ use $g=(0,1)$, scoring $v$. Follow Surface except at $(2,.1)$ when all inputs have the stated form and all calibration paths equal $(0,1)$, then buy two. Under $P$ Surface buys zero and $(1,-1)$ scores $u<a$ and fails at two. Thus $p=A_P=1$ and actual utility rises by $.8$ every time. Dominance holds everywhere. Under any alternative with mass $h$ off $(0,1)$, extra failure probability is at most $h(1-h)^n$. Replacing a fraction $1/N$ independently by $(1,-1)$ attains $d_n$ without ties. An independent switch probability scales both frequency and excess equally. Under the alternative law, this matching competitor exceeds the original risk budget by exactly the amount in the bound.

\noindent \textbf{Discrete counterexample.}
Fix $r=1$, $n\ge2$, $D=(1,0)$ and a single pair $(v,u)=(.65,.25)$ in this example. Require all inputs to equal this fixed input for the switch. The same $p=1$ and $.8$ improvement hold under the constant clean law. Yet this planner is valid under \emph{every exchangeable law}. A switch failure requires $n$ clean calibration records and a different test outcome. Only the latter holdout can add a failure. All scores for this input are at most $.65$ and at least two clean records tie at $.65$, so no strict exceedance is possible on this pool. This rules out dropping the tie correction even at frequency one.

\subsection{An Exact Ceiling for Atomless Alternatives}
\outlineentry{2}{\thesubsection. An Exact Ceiling for Atomless Alternatives}
\label{app:diffuse}

\noindent \textbf{Which witnesses can occur?}
Suppose only that $P$ has atomless scores. Neither a forecast density nor an absence of flags is required. Let $\mathcal P_X$ denote the record laws with the same input marginal $P_X$ and atomless scores. Some paths in the ordinary closure may be impossible with positive probability under \emph{every} such law. Form the finite measure
\[
 \nu(E)=\int\sum_{g\ {\rm admissible\ at}\ x}
 \ind\{\Sc(x,g)\in E\}\,dP_X(x),\qquad
 \mathcal T=\{t:\nu(\{t\})>0\}.
\]
This measure counts candidate scores, with multiplicity. Only its countable set of atoms matters. Put
\[
 \mathcal H_a^\circ(x)=\{g:\Sc(x,g)\le a,\ \Sc(x,g)\notin\mathcal T\},\qquad
 \mathcal I^\circ(B,c)=\{k\le B:M_k(c)=0\ \forall g\in\mathcal H_a^\circ(x)\}.
\]
Here the input marginal is specified to define the comparison class. Estimating the atoms from a calibration sample is a different problem. With a finite forecast grid the candidate scores form a finite set, so this atomless model cannot describe the replay law. Both the pooled criterion in \eqref{eq:pool} and the frequency bound in \eqref{eq:frequency} still apply to finite grids.

\noindent \textbf{Exact optimum at the rank budget.}
Under every $Q\in\mathcal P_X$ a draw has score outside $\mathcal T$ almost surely. Hence the forecast maximizer on $\mathcal I^\circ$ is uniformly valid at $r/N$ and dominates Surface. Conversely, among forecast-dominating planners using even the full ordered sample and a shared random seed, uniform validity at $r/N$ over $\mathcal P_X$ forces membership in $\mathcal I^\circ$ almost surely, simultaneously over settings, under every law in that class. The resulting quantitative bound is
\[
 \sup_{Q\in\mathcal P_X} R_\pi(Q)\ge r/N+d_n A_P^\circ,
\]
where $A_P^\circ$ uses the maximum in \eqref{eq:jointfreq} over paths with scores outside $\mathcal T$, with empty maximum zero. Indeed select a maximizing such path for each $x$ and retain the original outcome if none exists. The changed part assigns mass at most $\nu(\{t\})=0$ to every singleton outside $\mathcal T$ and none to $\mathcal T$. Thus the mixture remains in $\mathcal P_X$. The proof of \eqref{eq:jointfreq} now applies with witnesses outside $\mathcal T$ and with $\mathcal I^\circ$ in place of $\FullSet$. Since $P$ was arbitrary, both conclusions follow.

\noindent \textbf{Recovering the ordinary forecast ceiling.}
If every contrast $V_i-V_j$ with $0\le j<i\le K$ has no atoms, $\mathcal T\subseteq\{0\}$. Indeed every positive candidate score is one of finitely many affine functions of single contrasts with nonzero slopes. This condition allows singular joint forecasts. It does not guarantee that observed scores avoid zero, as $K=1$, $V_1$ uniform on $(0,1)$ and $g_1=1$ illustrate. We therefore retain the separate assumption that observed scores have no atoms.
\begin{itemize}
\item With arbitrary flags at $c=0$, failure means $Q_k<0$. If $k$ beats the ordinary $U^+$, both $k$ and the unrestricted short-tie forecast maximizer $j$ are excluded. The path $Q=J$ in Appendix~\ref{app:evalpolicy} fails both. Since $j$ is the zero-penalty choice, the path scores strictly above zero. It therefore also excludes $k$ from $\mathcal I^\circ$. Consequently both the ordinary forecast ceiling and the coefficient of the improvement probability $p$ in \eqref{eq:frequency} carry over without any deduction for ties.
\item Without flags at any price, use the same argument with $G=Q=J$, minimizing the total too. With flags at a positive price the conclusion still holds for improvements by purchases that strictly beat all shorter forecasts at that price. Such a purchase wins at its own cap with zero penalty, so any failing path has positive score.
\end{itemize}
Appendix~\ref{app:continuous} shows how the ordinary ceiling can fail for atomless alternatives with a constant contrast. If validity must also cover laws with atoms, the next argument restores the full closure on any atomless baseline.

\subsection{A Local Converse with Flags and Arbitrary Forecasts}
\outlineentry{2}{\thesubsection. A Local Converse with Flags and Arbitrary Forecasts}
\label{app:local}

If validity is also required under alternatives with ties, the ordinary closure is necessary on any atomless baseline, with arbitrary flags and forecasts. In this case the cost can be quadratic in the frequency of departures.

\noindent \textbf{Local bound.}
Let $P$ have atomless scores and let $1\le r\le n$. Keep the planner and dominance assumptions of Appendix~\ref{app:frequency}. For a fixed setting $(B,c)$, define the probability of a departure at each length and its maximum by
\[
 q_k=\Pr_{P^{\otimes N}}\{\pi(B,c)=k,\ k\notin\FullSet(B,c)\},\qquad q=\max_{1\le k\le B} q_k .
\]
For some law $H$ with $H_X=P_X$, every $Q_e=(1-e)P+eH$, $0\le e\le1$, satisfies
\begin{equation}
 R_\pi(Q_e)\ge r/N+e(1-e)^n q-ne^2/2,\qquad
 \sup_{Q:Q_X=P_X}R_\pi(Q)\ge r/N+\frac{q^2}{2n(1+2q)}.
 \label{eq:local}
\end{equation}
Thus validity at $r/N$ in even a total variation neighborhood with the same input marginal forces membership almost surely at each fixed setting under $P$. No forecast gain is required. The baseline $P$ must still have atomless scores. The conclusion holds simultaneously by the same finite grouping as in \eqref{eq:jointfreq}, using a minimizing witness for each group.

\begin{proof}
Fix a maximizing $k$. For each input choose the lowest scoring path failing at $k,c$, now allowing zero, and keep the original outcome if none exists. Again the choice is independent of calibration and produces at least $e(1-e)^n q$ additional failure probability. To control strict exceedances, pool the $N$ draws. Without a tie across descending ranks $r,r+1$, exactly $r$ holdouts strictly exceed their cutoffs. If a tie of size $s$ straddles the boundary, at most $s-1\le\binom{s}{2}$ exceedances are lost. Thus the deficit is bounded by the number of equal pairs. Each pair ties with probability at most $e^2$ since two independent scores cannot coincide with positive probability if either draw uses $P$. Divide by $N$ and use dominance to obtain the first inequality. Apply $(1-e)^n\ge1-ne$ and take $e=q/[n(1+2q)]$ to establish the second inequality.
\end{proof}

\noindent \textbf{Sharp leading constant for small frequencies.}
Take $r=1$, $K=2$, $w_i=i$, no flags and $t=.5$. With probability $1-p$ draw a low input $(V_1,V_2)=(t,t+u)$ with $u$ uniform on $(.1,.2)$ and $g=(1,-1)$. Otherwise draw a high input $(v,v)$ with $v$ uniform on $(.6,.7)$ and $g=(0,0)$. Scores are $u,v$, respectively. At $(B,c)=(1,0)$ switch from Surface to one on low inputs when $a>t$, following Surface everywhere else. Require the stated flag pattern for the switch. Dominance holds, and $g=(-1,0)$ witnesses exclusion with score $t$. Thus $q=(1-p)b$ where $b=1-(1-p)^n$.

For arbitrary $Q$ with these inputs, write $h$ for the mass of low inputs with $g_1=-1$. Low scores are at most $t$ by \eqref{eq:exit}, and these failing low inputs have score exactly $t$. Therefore an extra failure requires such a test input and at least one high calibration input. This has probability at most $hb$. With no high draws and at least two failing low draws, the pooled maximum ties, costing one strict exceedance. Accounting for this loss gives the bound
\[
 \sup_{Q:Q_X=P_X} R_\pi(Q)-1/N=
 \max_{0\le h\le1-p}\left\{hb-
 \frac{(1-p)^N}{N}\Pr\!\left[\mathrm{Bin}\!\left(N,\frac{h}{1-p}\right)\ge2\right]\right\}.
\]
Equality holds at each $h$ by replacing low outcomes independently with probability $h/(1-p)$ by $(-1,0)$ and retaining the original outcomes elsewhere. All high scores then exceed $t$, and the indicated tie is the only loss of strict exceedance.

As $p\downarrow0$ for fixed $n$, every maximizing $h$ tends to zero, since the subtracted term stays bounded away from zero on each $h\ge\delta>0$. Its expansion is $\frac n2(1-p)^{N-2}h^2+O(h^3)$ uniformly near $(p,h)=(0,0)$. Nonnegative objective therefore forces $h=O(b)$. Maximizing the leading quadratic and testing $h=b/n$ yields excess asymptotic to $b^2/(2n)\sim q^2/(2n)$. The failing low type has zero mass under atomless alternatives, which explains the difference in \eqref{eq:local}.

\subsection{Proof of Theorem~\ref{thm:gains} and a Comparative Guarantee}
\outlineentry{2}{\thesubsection. Exact Incremental Gains}
\label{app:increment}

\noindent \textbf{Exact range for a pair of purchases.}
Fix $x,\lambda$ and any $0\le a\le k\le K$. Set $d=k-a$, $v=u_k-u_a$ and
\[
 p_0=\max\{R_k,h_a\},\qquad q_0=\max\{J_k,u_a-v\},\qquad
 H=\max\{T_k,p_0+q_0\}.
\]
We claim that $\{G_k-G_a:g\in\mathcal H_\lambda(x)\}=\{H-a,H-a+1,\ldots,d\}$. The endpoints are sharp given the inputs and coverage. This statement concerns the full signed-path model. A specific grader may rule out some paths.

\begin{proof}
Increasing any step weakly raises all subsequent total gains and never lowers any margin. By the anchor characterization this preserves $\mathcal H_\lambda(x)$. Given any covered path, set its first $a$ steps to one. The difference $G_k-G_a$ is unchanged. Now $G_a=a$, $P_a=h_a$ and $Q_a=u_a$. Thus $P_k\ge h_a$ and $Q_k\ge u_a-v$. Theorem~\ref{thm:sharp} gives the remaining restrictions $P_k\ge R_k$, $Q_k\ge J_k$, $P_k+Q_k\ge T_k$. Together these inequalities give the lower bound on the incremental gain.

Conversely, take $q=q_0$ and $p=\max(p_0,T_k-q)$. Appendix~\ref{app:sharp} gives $T_k\le h_k+J_k$. Since $p_0\le h_k$ and $q_0\le u_k$, the pair is attainable and sums to $H$. For each $i\le k$, the maximal backward extension of this pair is
\[
 P_i=\min(h_i,p),\qquad Q_i=\min(u_i,q+u_k-u_i).
\]
At $i=a$ it gives precisely $P_a=h_a$, $Q_a=u_a$. The first $a$ steps therefore all equal one. Extending maximally forward completes a covered path. Now raise steps $a+1,\ldots,k$ to one, one unit at a time. Each change preserves coverage and raises the difference by one, up to $d$. This also covers $a=k$ and the origin-only case $\lambda=\infty$.
\end{proof}

\noindent \textbf{A simultaneous statement.}
Conditional on the observed inputs the possible gains can be enumerated as above, but the coverage guarantee is marginal. On the single event $\Sc(Z_N)\le\widehat\lambda$ all these intervals hold together, for every pair, cap and price. Subtract $cd$ to compare utilities. The only input beyond the pointwise projection in Theorem~\ref{thm:sharp} is the split at $a$. Once the arrays have been computed, a comparison costs constant time. Separate gain bounds do not suffice.

\noindent \textbf{Two comparisons from the same graded batch.}
The worked example in Appendix~\ref{app:case} has $h_2=2$, $h_{16}=5$, $T_{16}=1$ and $R_{16}=J_{16}=0$. Applying the same formula to two pairs gives the following endpoints, with costs included.
\begin{center}
\begin{tabular}{@{}lrrrrrr@{}}
\toprule
Comparison & $c$ & $a$ & $k$ & $H$ & Minimum & Maximum\\
\midrule
Surface to Select at cap twenty & $.05$ & 0 & 16 & 1 & $.20$ & $15.20$\\
Select at caps twelve and twenty & $0$ & 2 & 16 & 2 & $0$ & $14$\\
\bottomrule
\end{tabular}
\end{center}
In the second row subtracting the two certificates gives $L_{16}-L_2=1$. That difference overstates the guaranteed gain. A path repairing just the first flagged original and changing nothing else passes every anchor and has $G_{16}=G_2=1$. The second purchase can therefore add no correct answers even though its certificate is larger by one.

\noindent \textbf{When can one promise to improve on Surface?}
For $B=K,c=0$, Surface's first maximizer $a$ of $W$ has no positive anchor to its right. At every anchor $j\le a$, $L_j^0\le j$ and $J_j^0\le u_j$. Hence $T_k\le a-v$, $R_k\le h_a$, $J_k\le u_a-v$, giving $H=a-v$. Equivalently, repair all first $a$ positions and regress on every extra unflagged position, leaving extra flags unchanged. This path is covered. Hence an extra unflagged call makes negative incremental gain possible.

For general settings one can restrict \eqref{eq:band} to $k\ge a$ with $H-a\ge cd$. This test is necessary and sufficient for weak improvement on every covered path. The restricted set contains $a$, so its forecast maximizer still dominates Surface and preserves the joint failure event. This comparison describes a more demanding objective. The replays use \eqref{eq:select} throughout.

\subsection{Forecast Error on the Additional Calls Only}
\outlineentry{2}{\thesubsection. Forecast Error on the Additional Calls Only}
\label{app:scaled}

Fix $r\ge1$, take $\lambda=\widehat\lambda$, and let $a,k,d,v$ be as in Theorem~\ref{thm:gains}. Put $f=d-v=h_k-h_a$ and $\eta=(G_k-G_a)-(V_k-V_a)$. All inequalities here are pathwise, even when $\Sc>\lambda$. The residual $\eta$ is an analysis quantity. It is unknown before purchase. Any upper bound on it can be substituted, and no error at an intermediate prefix or on a calibration record is needed.

\noindent \textbf{Any increasing weights.}
Surface optimality and the unit step bound give, at every price,
\[
 U_k(c)-U_a(c)\ \le\ \min\{(1-c)d,\ \lambda(w_k-w_a)+\eta\}.
\]
For the zero-price refinements take $B=K$, so every anchor lies at or before $a$. With a smaller cap, later anchors could also certify $k$. When $v>0$, the condition $J_k\ge0$ can hold only if some positive anchor $j\le a$ satisfies
\[
 v\le u_k-u_j\le J_j^0\le\lceil j\rho_j\rceil\le\lceil W_a\rceil\le a .
\]
These bounds also hold for $v=0$ in the form $0\le\lceil W_a\rceil\le a$. Hence $k-f=a+v\le2a$. With $w_i=\operatorname{round}(1000\sqrt i)$ the discrepancy from $1000\sqrt i$ is at most $.5$ at each endpoint. This gives the replay bound with rounding.

\noindent \textbf{A finite bound that eliminates the cutoff.}
Write $b=k-f=a+v$. Dropping the final $f$ forecast steps costs at most $f$. Since $b\le K$, $V_b-V_a\le\lambda(w_b-w_a)$. If $a>0$, the previous display gives $v\le a-\lambda w_a+1$. Thus
\begin{equation}
 G_k-G_a\le \eta+f+(2a-b+1)(w_b/w_a-1).
 \label{eq:flagpower}
\end{equation}
When $a=0$ one has $b=0$ and the last term is taken to be zero. This bound uses the integer weights directly. One can maximize the last term over the integers $\lceil b/2\rceil\le a\le b$ to eliminate the observed Surface choice as well.

\noindent \textbf{Sharp scale for powers.}
For the power weights $w_i=i^\gamma$ with $0<\gamma\le1$, define the constant
\[
 C_\gamma=\max_{1/2\le x\le1}(2x-1)(x^{-\gamma}-1).
\]
For $b>0$, substituting $x=a/b$ in \eqref{eq:flagpower} gives $x\ge1/2$ and hence $x^{-\gamma}-1\le1$. It follows that
\[
 G_k-G_a\le f+C_\gamma(k-f)+1+\eta .
\]
The maximizing $x$ is the unique root in $(1/2,1)$ of $2x(1-\gamma)+\gamma=2x^{1+\gamma}$, by differentiation and strict concavity of the left side minus the right. In particular $C_1=3-2\sqrt2$ and $C_{1/2}\simeq .07855$. For each fixed $\gamma$, Appendices~\ref{app:gains} and~\ref{app:large} attain the leading coefficient when $f=0$, even with no flags and $\eta\le1$. We do not claim sharp dependence on $f$.

\noindent \textbf{When the cutoff is small.}
The direct bound also gives $G_k-G_a\le\lambda[k^\gamma-((k-f)/2)^\gamma]+\eta$ at zero price. Without flags, if $\lambda\le1$, this becomes $(1-2^{-\gamma})K^\gamma+\eta$. For positive prices the corresponding bound is $K^\gamma+\eta$. The constructions below attain both leading terms for $0<\gamma<1$ with bounded residual. For linear weights, $C_1 K+1+\eta$ at zero price and $(1-c)K$ at positive prices are sharper. Under the stronger conditions of no flags and prefix errors below one, $\eta<2$ and $\lambda<1$ follow automatically. The separate cutoff condition for sublinear weights cannot in general be dropped.

\subsection{Sharp Gains at Zero Price with a Bounded Cutoff}
\outlineentry{2}{\thesubsection. Sharp Gains at Zero Price with a Bounded Cutoff}
\label{app:gains}

\noindent \textbf{Which accuracy condition is needed?}
With $w_i=i^\gamma$, $0<\gamma\le1$, no flags, $B=K$, $c=0$ and $r\ge1$, we have
\[
 G_k-G_a\le
 \begin{cases}
 (3-2\sqrt2)K+1+\eta,&\gamma=1,\\
 (1-2^{-\gamma})K^\gamma+\eta,&0<\gamma<1,\ \widehat\lambda\le1.
 \end{cases}
\]
The leading constants apply whenever $\eta$ is bounded above by $o(K^\gamma)$ in the indicated regimes. For instance, the stronger condition $|V_i-G_i|<1$ throughout gives $\eta<2$ and $b_i(d_i)\le(V_i-[G_i]_+)/w_i\le(V_i-G_i)/w_i<1/w_i$ by comparison with zero. Thus it suffices for both bounds. We next construct populations with atomless scores for which every deployment attains the corresponding bound up to lower-order terms, uniformly over calibration draws.

Under the regularity conditions in Appendix~\ref{app:diffuse} that recover the ordinary ceiling, the same forecast bounds apply almost surely to any forecast-dominating full-data planner uniformly valid over that class at $r/N$. Use the residual on its own additional calls when translating to realized utility. Validity must also cover populations with inaccurate forecasts.

\noindent \textbf{Matching continuous populations.}
Fix $\gamma$ and take $K$ sufficiently large. Use no flags and put
\[
 (a,s_+)=
 \begin{cases}
 (\lceil K/\sqrt2\rceil,\,2-K/\lceil K/\sqrt2\rceil),&\gamma=1,\\
 (\lceil(K+K^\gamma)/2\rceil,\,1),&0<\gamma<1 .
 \end{cases}
\]
Then $a-s_+ a^\gamma\ge K-a$. Let $s$ be uniform on $(s_+-1/K,s_+)$ and let $e_i$, $2\le i\le K$, be independent uniforms on $(0,K^{-3})$, independent of $s$. Set $\tau=s_+-2/K$. Given these independent draws, define the forecast by
\[
 V_1=s,\qquad V_i-V_{i-1}=
 \begin{cases}
 1-e_i,&2\le i\le a,\\
 \tau(w_i-w_{i-1})-e_i,&a<i\le K.
 \end{cases}
 \qquad G_i=\lfloor V_i\rfloor .
\]
These increments lie in $(0,1)$ since $w_i-w_{i-1}\ge\gamma K^{\gamma-1}$. Thus the forecasts have a joint density, steps are admissible and all errors are below one. The first prefix scores $s$. Up to $a$ the fractional parts are at most $s$, so $b_i(d_i)\le s/w_i$. Beyond $a$ the bound $1/w_i<s$ applies. Therefore $\Sc=s$ and every realized cutoff lies strictly between $\tau$ and $s_+$.

For every such cutoff, $W$ increases from index one to $a$ and decreases afterwards. Concavity gives $(w_a-w_j)/(a-j)\le w_a/a$ for $1\le j<a$. Combining these inequalities with the comparison against the empty prefix gives
\[
 a\rho_a\ge a-1+s-aK^{-3}-\widehat\lambda a^\gamma>K-a-1.
\]
Thus Surface buys $a$, and $\lceil a\rho_a\rceil\ge K-a$ certifies $K$. Since forecasts increase, Select buys $K$. Its realized gain is $\tau(K^\gamma-a^\gamma)+O(1)$ uniformly, so the two upper bounds are attained to leading order on every draw.

\noindent \textbf{One population for a price interval.}
For $K=25m$, take $a=20m$, $\gamma=1$, $s$ uniform on $(.45,.5)$ and $\tau=.4$. Use the same noise and rounding rule. The same calculation gives $a\rho_a>10m-1$ and $J_K\ge5m$. Throughout $[0,.20]$ Surface buys $a$ and Select buys $K$. Since $G_a=a-1$ and $G_K=a-1+2m$, the net gain is $2m-5mc\ge m$.

\noindent \textbf{Reversals without ties.}
With linear weights, take $K=2$, independent uniform $v\in(.65,.75)$, $u\in(.2,.25)$, $V=(0,v,v+u)$ and $g=(1,-1)$. All errors are below one and $\Sc=u$. At $(2,0)$ the first anchor certifies both calls and Select buys them. Surface buys one when $\widehat\lambda\ge u$, with probability $1-r/N$. On those draws Select loses one.

\subsection{Why the Extremum Changes at a Positive Price}
\outlineentry{2}{\thesubsection. Why the Extremum Changes at a Positive Price}
\label{app:pricegain}

Fix $0<c<1$. The comparison at price zero in Appendix~\ref{app:gains} uses the last positive anchor. At a positive price the last anchor can lie well beyond the Surface purchase, since a purchase that wins only at lower prices can still be certified at $c$. Take no flags, $r\ge1$ and $B=K$. We give the construction for the positive-price bounds in Appendix~\ref{app:scaled}.

\noindent \textbf{Upper bounds.}
For $k\ge a$, the signed steps give $U_k(c)-U_a(c)\le(1-c)(k-a)$. For $\gamma<1$ the forecast comparison also gives $K^\gamma+\eta$ when $\widehat\lambda\le1$. As at zero price, only the residual on the additional calls enters. The construction below has $\eta\le0$ there. Appendix~\ref{app:flagscale} analyzes what happens when the penalty can grow with the horizon.

\noindent \textbf{A strictly separated forecast.}
For each sufficiently large horizon $K$, choose the parameters so that
\[
 0<2\delta<\min\{c,\ cK-\lceil cK\rceil+1\}.
\]
Even integer $cK$ permits this choice. With no flags, take $V^0_i=s_0+(i-1)h$ for $1\le i\le K$, where
\[
 s_0=\begin{cases}
 1-(cK-2\delta)/(K-1)-K^{-2}, &\gamma=1,\\
 1-1/K, &0<\gamma<1 ,
 \end{cases}\qquad
 h=\frac{cK-2\delta+s_0(K^\gamma-1)}{K-1}.
\]
Both $s_0$ and $h$ belong to $(0,1)$. For linear weights $h=1-K^{-2}$, and otherwise $h$ tends to $c$. Put $W_i^0=V_i^0-s_0 i^\gamma$. The sequence from $1$ through $K$ is convex, $W_1^0=0$, and $W_K^0=cK-2\delta>0$. Thus for $1\le j<K$,
\[
 W_j^0\le\frac{j-1}{K-1}W_K^0<\frac{j}{K}W_K^0 .
\]
Thus the origin determines $\rho_K^0=W_K^0/K$. Substituting the values of $s_0$ and $h$ gives
\[
 W_j^0<cj\quad(1\le j\le K),\qquad
 K\rho_K^0>\lceil cK\rceil-1,\qquad V_K^0-cK=s_0 K^\gamma-2\delta>0 .
\]
Surface uniquely prefers zero. The rounded anchor at $K$ certifies $K$ and $h>c$ makes $K$ the unique forecast maximizer.

\noindent \textbf{An i.i.d.\ population without ties.}
Draw $V_{1:K}$ uniformly from a sufficiently small open cube about $V^0_{1:K}$ and set $G_i=\lfloor V_i\rfloor$. Choose radius less than $K^{-3}$. All step constraints remain strict. For $\gamma=1$ all $V_i$ are strictly between $i-1$ and $i$, so the fractional parts decrease with $i$ and are at most $V_1$. For $\gamma<1$, $1/w_i\le2^{-\gamma}<V_1$ for $i\ge2$ once $K$ is large enough. In either case \eqref{eq:exit} gives $\Sc=V_1$, since $G_1=0$. The score is atomless. By continuity of the finitely many strict purchase inequalities in $(V,\lambda)$, choose the cube small enough that they hold for every forecast in it and every cutoff in its first-coordinate range. Every calibration draw gives the same purchases, with winning threshold strictly below $c$. The gain is
\[
 G_K-cK=s_0 K^\gamma+O(1)
 =\begin{cases}(1-c)K+O(1),&\gamma=1,\\ K^\gamma+O(1),&0<\gamma<1.\end{cases}
\]

\noindent \textbf{Scope of the price effect.}
The construction works for each fixed price and may depend on it. The interval where $K$ is certified above its winning prices has width at most $1/K$ here. The separate $K/25$ construction in Appendix~\ref{app:gains} gives up the sharp constant to keep a fixed price interval and a fixed score range. Neither conclusion requires ties or a rare calibration event. Both examples allow the underlying forecast distribution to change as the horizon increases.

\subsection{Matching Linear Gains at Zero Price with Sublinear Weights}
\outlineentry{2}{\thesubsection. Matching Linear Gains at Zero Price with Sublinear Weights}
\label{app:large}

Why can a square-root penalty permit a linear difference? In Appendix~\ref{app:gains} a uniformly small prefix error also bounded the calibrated multiplier. A forecast can be accurate on the additional calls while a long earlier run of overprediction raises this multiplier. The following example separates these two effects in the absence of flags and ties.

\noindent \textbf{Construction.}
Fix $0<\gamma<1$, $w_i=i^\gamma$, $B=K$ and $c=0$. Let $x$ maximize $C_\gamma$ in Appendix~\ref{app:scaled}, set $a=\lceil xK\rceil$ and write
\[
 L=\frac{2a-K}{a^\gamma},\qquad m=\lfloor L^{1/(1-\gamma)}\rfloor,\qquad
 \tau=m^{1-\gamma}-K^{-1}.
\]
Both $m$ and $a-m$ scale linearly as $m/a\to ((2x-1)/x)^{1/(1-\gamma)}\in(0,1)$. For independent $e_i\sim U(0,K^{-3})$, set
\[
 V_i-V_{i-1}=
 \begin{cases}
 1-e_i,&i\le a,\\
 \tau(w_i-w_{i-1})-e_i,&i>a,
 \end{cases}
 \qquad G_i=
 \begin{cases}
 0,&i\le m,\\
 i-m,&m<i\le a,\\
 a-m+\lfloor V_i-V_a\rfloor,&i>a .
 \end{cases}
\]
Forecast increments are in $(0,1)$. In the tail $\tau(w_i-w_{i-1})$ is bounded away from zero for large $K$ and at most $\gamma$ by concavity and $\tau<a^{1-\gamma}$. The gain therefore changes by zero or one at each step. Independent continuous perturbations give the forecast a joint density. Although $V_m-G_m$ grows linearly, the residual of the calls after $a$ is in $(-1,0]$.

\noindent \textbf{All scores lie in the same narrow interval.}
At $m$, $d_m=0$ and comparison with the origin gives $b_m(0)=V_m/m^\gamma$. Indeed $V_i/i^\gamma$ increases strictly up to $a$, since $i^{1-\gamma}-(i-1)^{1-\gamma}\ge(1-\gamma)K^{-\gamma}$ dominates the perturbation $K^{-2}$. Every earlier score is smaller. For $m<i\le a$, comparison with zero bounds the score by $m/(m+1)^\gamma$, strictly below $V_m/m^\gamma$ for large $K$, since $1-(m/(m+1))^\gamma$ is of order $1/m$. For $i>a$ the corresponding bound is $(m+1)/a^\gamma$, which is again smaller because $m/a$ stays bounded away from one. Taking the maximum over all prefix lengths yields
\[
 \Sc=V_m/m^\gamma\in(\tau,m^{1-\gamma})\subseteq(\tau,L].
\]
The score has no atoms, and for every $r\ge1$ the corresponding calibration cutoff lies in this interval.

\noindent \textbf{Decisions and gain.}
For each such cutoff, concavity gives $(w_a-w_j)/(a-j)\le w_a/a$ for $0\le j<a$. It follows that $a\rho_a\ge a-aK^{-3}-L a^\gamma>K-a-1$. The adjusted forecast decreases strictly past $a$ since $\widehat\lambda>\tau$. Surface thus buys $a$ and the rounded anchor certifies $K$. Positive increments make Select buy $K$, yielding incremental gain
\[
 G_K-G_a=\tau(K^\gamma-a^\gamma)+O(1)=C_\gamma K+O(1)
\]
uniformly in calibration and deployment. The last equality uses $m^{1-\gamma}=L+O(K^{-\gamma})$ and $a=xK+O(1)$. Consequently an upper bound of order $K^\gamma$ cannot follow solely from accuracy on the additional calls.

\subsection{Flags Can Change the Scale of the Penalty}
\outlineentry{2}{\thesubsection. Flags Can Change the Scale of the Penalty}
\label{app:flagscale}

\noindent \textbf{Why total gain error is insufficient.}
Take $0<\gamma<1$, $K=m$, flags on the first $m-1$ steps, and $g=(1,\ldots,1,-1)$. For $0<\epsilon<(1-\gamma)/2$ set $V_i=i-1+\epsilon$ for $1\le i<m$ and $V_m=m-1-\epsilon$. Every prefix error is below one. Yet $Q_m=-1$, so $d_m=0$ even though $G_m=m-2$. The ratios $V_i/i^\gamma$ increase to $m-1$ and the final ratio is larger still for large $m$, since the last increment $1-2\epsilon$ exceeds $\gamma$. Thus $b_m(0)=V_m/m^\gamma$ grows as $m^{1-\gamma}$. Thus a small error in the forecast of total gain at every prefix can coexist with a loss relative to the fallback that accepts only flagged repairs.

\noindent \textbf{Sharp positive-price bound with flags.}
Fix $0<c<1$ and $B=K$. The universal upper bound is $(1-c)K$. For linear weights Appendix~\ref{app:pricegain} already attains the leading term. For $0<\gamma<1$ we now attain it on every deployment with flags, continuous scores and bounded error on the extra calls. The example does not impose a bound on the cutoff.

Let $\theta=(1-c)^{1/(1-\gamma)}$, $m=\lfloor\theta K\rfloor$ and take $K$ sufficiently large that $2\le m<K$. Flag just the first $m-1$ steps. Take every step to be a repair except for a regression at $m$. Thus $Q_m=-1$ and $Q_{m+1}=0$. Set
\[
 0<\delta<\min\{c,\ cK-\lceil cK\rceil+1\},\qquad
 h=\frac{cK-\delta}{K-m^{1-\gamma}K^\gamma},\qquad V_i^0=hi .
\]
The denominator is $cK+O(1)$ and at least $cK$, so $c<h<1$ for large $K$ and $1-h=O(1/K)$. The score is $s=hm^{1-\gamma}$. At $m$ the origin binds because $V_i^0/i^\gamma$ strictly increases, and $d_m=0$. Every earlier local score vanishes. At each later position $i>m$, comparison with the empty prefix and the identity $G_i=i-2$ give an upper bound of $2/i^\gamma$.

At penalty $s$, $W_i^0=hi-si^\gamma$ has $W_K^0=cK-\delta$. Its ratios $W_i^0/i$ are strictly increasing, so $\rho_K^0=c-\delta/K$ and Surface strictly prefers zero. The anchor at $K$ gives $L_K^0=\lceil cK\rceil$ and $J_K\ge0$. Thus even the evaluated Select rule certifies $K$ and chooses it because $h>c$. The difference in realized utility between buying all $K$ calls and abstaining is
\[
 (1-c)K-2,\qquad \eta=K-2-hK=O(1).
\]
As in Appendix~\ref{app:pricegain}, draw the forecast vector uniformly from a sufficiently small open cube around this center. The step restrictions, the identity of the binding score and its competitor, and the decision comparisons are strict. Choose the cube so the inequalities hold for all pairs of forecasts and induced scores in it. The resulting score $V_m/m^\gamma$ is atomless and both purchases are unchanged. Only the displayed residual changes, by a bounded amount.

These constructions allow the flag pattern and the forecast law to vary with $K$. They explain why the finite bounds use the observed cutoff and flag counts. They do not predict the scale of a typical gain in the replays.

\section{Paired Benchmark and Replay Protocol}
\outlineentry{1}{\thesection. Paired Benchmark and Replay Protocol}\label{app:protocol}
\subsection{From Prompts to Paired Grades}
\outlineentry{2}{\thesubsection. From Prompts to Paired Grades}

For each prompt, we pair one greedy Qwen3-0.6B answer with each of five sampled Qwen3-4B answers \citep{qwen32025}. The larger model sees only the prompt. Comparing both answers on the same item separates repairs from regressions. Table~\ref{tab:pairs} shows that LiveCodeBench's mean gain of ten answers per round combines 62 repairs with 52 regressions.

\begin{table}[!ht]
\centering
\caption{\textbf{Outcomes if every answer were replaced.} First counts correct originals. Lost counts the subset missed on every retry. Repairs, regressions and their difference (gain) are means per round over all $N$ prompts. We use batch size $s$ and horizon $K$.}
\label{tab:pairs}
\small\setlength{\tabcolsep}{3pt}
\begin{tabular*}{\linewidth}{@{\extracolsep{\fill}}lrrrrrrrr@{}}
\toprule
Dataset & $N$ & First & Lost & Repairs & Regressions & Gain & $s$ & $K$\\
\midrule
ARC-Easy          & 2,376 & 1,487 & 39 & 789.8 & 41.2 & 748.6 & 118 & 50\\
ARC-Challenge     & 1,172 & 513 & 36 & 544.0 & 38.6 & 505.4 & 58 & 50\\
MMLU-Pro          & 5,000 & 964 & 339 & 1,398.0 & 362.0 & 1,036.0 & 250 & 50\\
HumanEval+        & 164 & 43 & 2 & 71.2 & 2.0 & 69.2 & 8 & 8\\
MBPP+             & 378 & 143 & 10 & 104.0 & 12.2 & 91.8 & 18 & 18\\
CRUXEval-O        & 800 & 138 & 58 & 107.8 & 67.4 & 40.4 & 40 & 40\\
LCB Execution     & 479 & 73 & 47 & 62.0 & 52.0 & 10.0 & 23 & 23\\
Spider            & 1,034 & 219 & 25 & 416.4 & 27.8 & 388.6 & 51 & 50\\
BIRD              & 1,534 & 109 & 16 & 485.2 & 20.0 & 465.2 & 76 & 50\\
\midrule
Total & 12,937 & 3,689 & 572 & 3,978.4 & 623.2 & 3,355.2 & & \\
\bottomrule
\end{tabular*}
\end{table}

We ran both models locally in \texttt{llama.cpp} with \texttt{Q4\_K\_M} weights, thinking disabled and no tools. Sampling used temperature .7, top-$k$ 20, top-$p$ .8 and minimum probability zero. For each seed we add the round offset $a\in\{101,\ldots,105\}$ to the first 32 bits of the SHA-256 digest of \texttt{dataset|id} reduced modulo $4\times10^9$. Both models share output limits and graders.

\noindent \textbf{Question answering (64 tokens).}
We use both ARC test sets \citep{arc2018} and sample 5,000 of 12,032 MMLU-Pro test questions \citep{mmlupro2024} proportionally by subject, allocating by largest remainder and sampling without replacement in sorted subject order (PCG64 seed 20261221). Even truncated replies pass if exactly one distinct label occurs at line starts. The parser can miss a second label on the same line, reading \texttt{B, H} as B on MMLU-Pro item 5746.

\noindent \textbf{Code generation (768 tokens).}
Given function signatures and available imports, we evaluate HumanEval+ v0.1.10 and MBPP+ v0.2.0 with base and additional tests in isolated WASI guests \citep{humaneval2021,mbpp2021,evalplus2023}. The local runtime limits libraries, memory and instructions. On Mbpp/255, the reference and all five large-model retries passed a memory retest at 1,792 MiB after exhausting 128 MiB. For this item we report the grades from the retest. On HumanEval/32 the reference failed to pass consistently, and all six evaluated answers received zero.

\noindent \textbf{Output prediction (96 tokens).}
We compare restricted Python literal values on CRUXEval-O and LiveCodeBench Execution-v2 \citep{cruxeval2024,livecodebench2024}. The grader rejects answers that echo the call or supply an executable expression. The 479 LiveCodeBench prompts in this evaluation come from 92 distinct source problems.

\noindent \textbf{Text-to-SQL (384 tokens).}
We provide the schema and, for BIRD, the supplied evidence. We run one query in read-only SQLite on Spider 1.0 and BIRD (June 2024) development data \citep{spider2018,bird2023}. Spider uses test-suite execution with default removal of \texttt{DISTINCT} \citep{spiderexec2020}. BIRD compares sets of result tuples.

\noindent \textbf{Scope of the sample.}
We omit APPS because auxiliary features are incomplete and 17 outcomes unresolved. The nine retained datasets have a common set of forecasts, scores and screening records. Within each round we use the same tasks for every rule. On the deployment batch, outcomes of unpurchased retries enter only the retrospective evaluation.

\subsection{Information Before and After Purchase}
\outlineentry{2}{\thesubsection. Information Before and After Purchase}

Figure~\ref{fig:rank} compares rankings after recalibration. We hold the forecast model and screen fixed. Only the screen sees the retry.

\noindent \textbf{Scores from the small model.}
Length counts characters. Mean negative log likelihood averages recorded token losses, including the end token when available. We replay the greedy answer under teacher forcing for four more scores. LM-Polygraph \citep{fadeeva23poly} computes entropy, negative Self-Certainty \citep{kang2025selfcertainty} and negative BoostedProb \citep{dinh2025boosted} from full-vocabulary probabilities. BoostedProb also needs token IDs, reconstructed from bytes at merged positions. On MMLU-Pro, replay resolves two encodings for item 9572 and supplies the most likely last token for truncated item 7938. Logit Magnitude \citep{zhu2026logit} applies patience aggregation to norms of the top 20 logits. Spectral \citep{walha2025spectral} embeds five extra small-model samples with BGE-M3. These costs fall outside the quota.

\noindent \textbf{Scores from historical examples.}
ARC training provides 3,254 pairs for 3,246 stems. In each round, UCCI \citep{kotte2026ucci} uses 649 stem clusters to calibrate mean top-two probability gaps against first-answer errors. RouteFM \citep{lai2026routefm} uses BGE query embeddings and 128 pairs to predict the difference in quality between models. Three ridge regressions use standardized prompt and answer lengths, their ratio and line count with penalty one to predict error, repair or net gain. CRE-QE \citep{moslem2026cre} uses a pretrained second-stage gate on prompt, answer and token count.

\noindent \textbf{Training across datasets.}
We train on other datasets in the same round, excluding both ARC groups for ARC targets. We remove matches on normalized text, question stems, code bodies, function names or SQL questions, and near matches with hashed unigram and bigram TF--IDF cosine similarity at least .90. Scaling can use unlabeled target features.

Two Extra Trees models with 52 trees each predict repairs, harms and gains from the prompt, greedy answer and mean token loss. One also sees auxiliary samples and further uncertainty scores. Write $\hat f,\hat h,\hat g$ for their averaged predictions. Let $C$ and $V_{\rm valid}$ be the fractions of five small-model samples agreeing with the normalized greedy answer and passing the parser, respectively. Writing $z$ for within-group standardization, Relative ranks tasks in decreasing order of
\[
 z\bigl(\log(1+4\hat f)-\log(1+12\hat h)\bigr)+.4z(-C-.3V_{\rm valid})+.25z(\hat g).
\]
Guard uses the augmented model alone and adds the same agreement term to $z(\hat g-\hat h)$ for that model. We chose the ranking coefficients during exploration on this archive. The \emph{By gain} ranking sorts forecast increments, breaking ties with Relative. The other rankings break ties deterministically using a fixed hash of the dataset name and item identifier.

\noindent \textbf{Forecasting the effect of screening.}
After rejecting invalid retries and identifiable ties, the screen accepts a retry if the original is flagged or a 48-tree model using both answers predicts that repair is likelier than harm. To avoid indirect dependence on the target dataset, we regenerate donor decisions with three folds, training a 24-tree screen on the other two folds each time. These decisions train two 36-tree forecasters, one per flag value, on 565 candidate pre-purchase features. Each increment estimates the probability of an accepted repair minus that of an accepted regression, rounded to $10^{-6}$. The latter probability is zero at flags. Screen and forecast forests use a minimum leaf size of six and a feature fraction of .15.

\noindent \textbf{Replaying a round.}
We seed NumPy's default generator with $(20261226,191,j,a)$, indexing ARC-Easy, ARC-Challenge, CRUXEval-O, LCB Execution, MMLU-Pro, Spider, BIRD, HumanEval+ and MBPP+ from $j=0$. Each of 500 permutations gives 20 equal blocks after discarding the remainder. Each block takes one turn in deployment, calibrated on the other 19. Since rotations share grades and training data, they measure sensitivity to assignment within this archive. Appendix~\ref{app:checks} explains how we checked the information available to each policy before and after the purchase decision.

\section{Checks on the Calibration Pipeline}
\outlineentry{1}{\thesection. Checks on the Calibration Pipeline}
\label{app:checks}

\subsection{Observable Flags and Information Boundaries}
\outlineentry{2}{\thesubsection. Observable Flags and Information Boundaries}

The fallback in Section~\ref{sec:bench} requires $D_i=1\Rightarrow Y_i^0=0$. A missed error can reduce its gain, but flagging a correct answer can invalidate $P_k\ge0$. We flag only violations of requirements imposed by the local grader. Choice answers and execution outputs must parse, programs must be nonempty and pass the pinned syntax check, and SQL must pass format and syntax checks. These checks certify failure under the local grader even when a human might accept the answer.

After aligning task IDs, all 686 flagged originals among 12,937 prompts and all 687 vetoed retries among 64,685 samples received zero. All 17,775 pairs deemed equivalent had identical grades. The groups can overlap, for instance when both answers are invalid. Changing graders requires rechecking these conditions or disabling the corresponding flags.

\noindent \textbf{Preventing indirect use of target outcomes.}
A stored donor decision may come from a screen trained on the target dataset. We therefore partition donor tasks separately for each target with seed sequence $(20261226,901,j)$ across all five rounds. The out-of-fold screen labels the training data for the forecast. We fit the deployed screen separately.

The four forecast outcomes are an accepted repair on a flagged answer, an accepted repair on an unflagged answer, an accepted regression and an accepted tie on an unflagged task. The remaining probability covers rejected retries and accepted ties on flagged tasks. With probabilities $p_{i1},\dots,p_{i4}$ in that order for task $i$, we compute
\[
 V_k=\sum_{i=1}^k 10^{-6}\operatorname{round}\!\left(10^6(p_{i1}+p_{i2}-p_{i3})\right).
\]
On flagged tasks only the first event is possible among these four. On other tasks its probability is zero. We check these structural zeros, probability mass, task alignment and donor exclusions over all 45 dataset--round combinations. Exchangeability concerns the paths across batches and does not require these predicted probabilities to be calibrated.

\subsection{Discrete Decisions and Independent Reconstruction}
\outlineentry{2}{\thesubsection. Discrete Decisions and Independent Reconstruction}

Rounding can change a tie or an integer ceiling. Given the rounded increments and integer weights, the implementation compares rational endpoints by cross multiplication and a reference calculation uses exact fractions. At fixed $(B,c)$ the upper hull of $(w_k,V_k-ck)$ gives the winning intervals in Appendix~\ref{app:scope}. Interior collinear points lose shorter-prefix ties. The joint score compares each nonempty prefix against every shorter prefix, including the empty one.

We enumerated signed paths through length three with forecast increments in $\{-1,-.5,0,.5,1\}$ at breakpoints and intervening prices. An independent implementation reconstructed bounds directly from all anchors without the two passes of Appendix~\ref{app:prop}. It matched all 15 quantities within $10^{-9}$ for 8,640 combinations of 16 rankings, 9 datasets, 5 rounds, 4 prices and 3 jointly calibrated rules. This checks arithmetic on the archive. Generalization remains an empirical question.

\noindent \textbf{Checking the two directions of Proposition~\ref{thm:select}.}
For lengths one through three we separately enumerated forecast increments in $\{-1,0,.5,1\}$, binary flags, compatible signed paths and penalties including score boundaries and infinity. We checked every cap at and between price breakpoints. All 50,843 path and penalty combinations verified joint event equality and the ordering of purchases and forecast utilities. The proof covers arbitrary finite horizons and strictly increasing weights.

\clearpage
\section{A Worked Decision on CRUXEval-O}
\outlineentry{1}{\thesection. A Worked Decision on CRUXEval-O}
\label{app:case}
\begin{figure}[!ht]
\centering
\includegraphics[width=.89\linewidth]{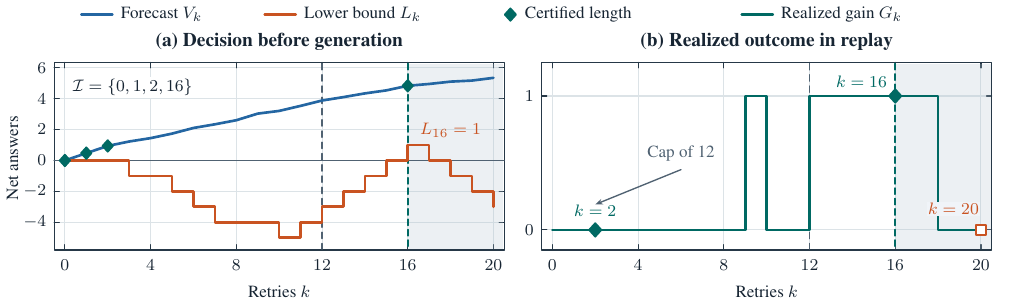}
\caption{\textbf{The same batch before and after purchase.} (a) The forecast and bounds are available before purchase. At $c=0$, Select chooses two calls for $B=12$ and sixteen for $B=20$. (b) Archived grades reveal the gain of every prefix. The vertical line marks the smaller cap of twelve calls, and the shaded region shows the four credits that Select leaves unused at the larger cap.}
\label{fig:case}
\end{figure}

\begin{figure}[!ht]
\centering
\includegraphics[width=.88\linewidth]{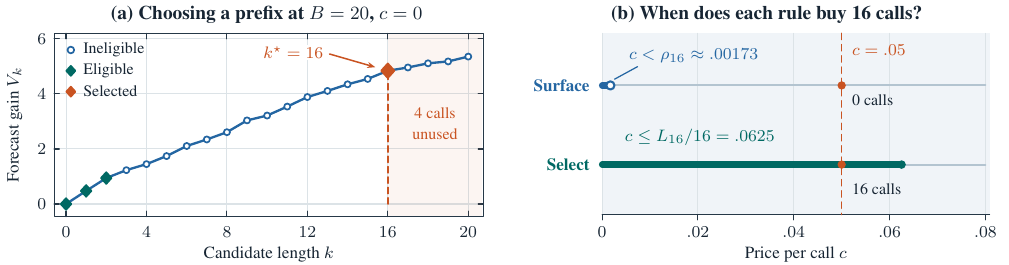}
\caption{\textbf{Why Select can buy sixteen calls when Surface buys none.} (a) Both buy sixteen at zero price. (b) Surface stops at $\rho_{16}\approx .00173$. Rounding up the gain bound certifies sixteen through $c=1/16$, including $.05$.}
\label{fig:balance}
\end{figure}

\noindent \textbf{What sets the threshold.}
The forty tasks in Figures~\ref{fig:method} and~\ref{fig:balance} are from CRUXEval-O, seed offset 101, partition 34, deployment block 16 (zero-based indices). As in the budget sweep, we use Relative with $K=20$ and $w_k=\operatorname{round}(1000\sqrt{k})$. Calibration block 12 attains the maximum score. At length 20 it has $G_{20}=2<P_{20}=3$, so $d_{20}=0$. The binding competitor in \eqref{eq:exit} is zero. Thus $\widehat\lambda=5.381567/4472$. At exactly this penalty and zero price the tie goes to zero.

\noindent \textbf{What the new batch reveals before purchase.}
Its flagged positions are $1,2,4,8,9$. The only positive anchor occurs at 16 calls, with $V_{16}=4.841299$ and $w_{16}=4000$. Comparing with zero gives the binding price
\[
 \rho_{16}=(4.841299-4000\widehat\lambda)/16\approx .0017333 .
\]
Thus $\lceil16\rho_{16}\rceil=1$ and the margin bound is $\max(0,1-5)=0$. Since positions 16 and 17 are unflagged, propagating one step in either direction gives $(L_k,J_k)=(0,-1)$ at both 15 and 17. Checking only total gain would admit both neighbors at zero price. Requiring $J_k\ge0$ excludes them while retaining sixteen. Eligibility therefore need not form an interval.

\noindent \textbf{What changes with the budget or price.}
At price zero the eligible lengths are $0,1,2,16$. The forecast favors two calls at cap twelve and sixteen at cap twenty. At cap twenty and price $.05$ only zero and sixteen qualify. Surface buys nothing since $.05>\rho_{16}$. Select buys sixteen since $V_{16}-.05(16)>0$. Its certified utility is $1-.80=.20$. The gain certificate continues to cover the cost of sixteen calls up to and including $c=1/16$. Above that price only abstention qualifies.

\noindent \textbf{What the grades reveal.}
Call nine repairs a flagged original, ten spoils an answer and twelve restores the gain. Call sixteen changes nothing. Its certificate covers the whole prefix. Call eighteen erases the gain. We selected this batch after inspecting the trajectories. Table~\ref{tab:percent} puts this individual decision in context by averaging over all rotations.

\clearpage
\section{Budget Sweeps Within Each Dataset}
\outlineentry{1}{\thesection. Budget Sweeps Within Each Dataset}
\label{app:curves}
\begin{figure}[!ht]
\centering
\includegraphics[width=\linewidth]{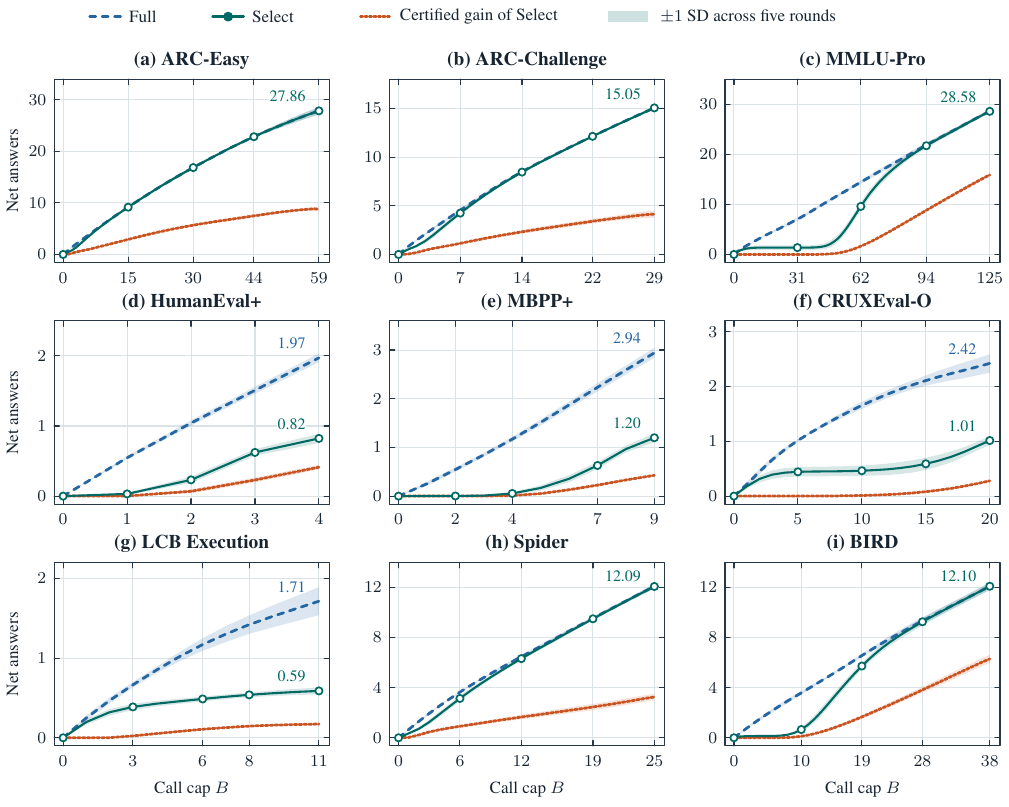}
\caption{\textbf{How much do additional credits buy?} Each panel uses one calibration per rotation at $K=\lfloor .50s\rfloor$ and compares every integer cap at zero price. The dashed blue and solid green curves give mean realized gains for Full and Select. The dotted curve gives Select's mean lower bound. Shading spans one sample standard deviation across the five round means. Each panel uses its own axes.}
\label{fig:curves}
\end{figure}

\noindent \textbf{Reading the curves.}
The vertical distance between Full and Select measures how much gain changes when the service can leave credits unused. In contrast, the distance from Select to the dotted curve measures the gap between mean realized and certified gains. A policy can choose almost the same lengths as Full while certifying much less than it earns.

\noindent \textbf{Average and individual paths.}
Mean gains for Full and Select are nondecreasing on every dataset in this sweep. However, an individual batch may lose a repair. On CRUXEval-O, raising the cap from 30\% to 50\% reduces Select's gain on 2.04\% of replays. The bands show variation across round means. They do not describe dispersion across individual batches.

\clearpage
\section{The Cost of Partial Purchases}
\outlineentry{1}{\thesection. The Cost of Partial Purchases}
\label{app:inside}

A saving of ten calls has different implications if it comes from declining a ten-call batch or buying forty of fifty calls. To isolate partial purchases in Figure~\ref{fig:task}, we return to the main horizon $B=K=\min(50,s)$, fix $c=0$ and use Relative. We compare Select and Full on those batches for which Select chooses an interior length $0<k^\star<K$.

\begin{figure}[!ht]
\centering
\includegraphics[width=\linewidth]{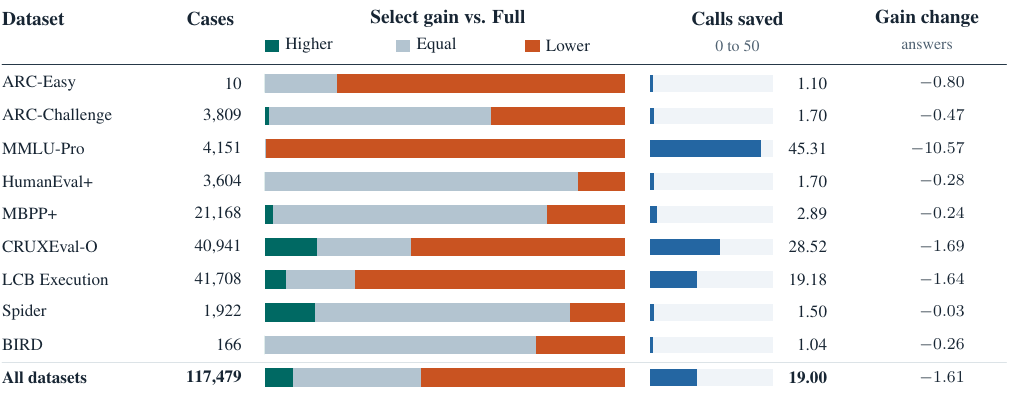}
\caption{\textbf{Consequences of buying a partial prefix.} Each row conditions on $0<k^\star<K$. The first numeric column counts such purchases. The stacked bar compares the gains from Select and Full on the same batches. The last columns show mean calls saved and mean change in correct answers relative to Full. The pooled row weights each interior decision equally.}
\label{fig:inside}
\end{figure}

\noindent \textbf{Conditional gains and losses.}
Of 450,000 deployments, 117,479 have an interior decision. Among them, Select improves on Full in 7.91\%, ties in 35.51\% and loses in 56.59\%. The mean difference is $-1.61$ answers for 19.00 calls saved. Conditioning on Select's own decision changes the distribution, so the marginal 5\% guarantee need not apply.

\noindent \textbf{Variation across datasets.}
On MBPP+, 16,096 of 21,168 interior decisions reach Full's score exactly. Select saves 2.89 calls on average across all 21,168 interior decisions, with a mean loss of .24 answers. On MMLU-Pro, interior decisions are much less frequent. When they occur, the policy saves 45.31 calls on average and gives up 10.57 correct answers. The loss per partial purchase is therefore large even though only 8.30\% of deployments in the group choose an interior length.

\noindent \textbf{Why the pooled row differs from the main comparison.}
The two execution datasets account for 82,649 of the 117,479 interior choices. ARC-Easy accounts for just ten. Averages conditional on an interior choice therefore place much greater weight on execution tasks. The unconditional comparison in Table~\ref{tab:main} gives the datasets equal weight and includes complete abstention. Across all decisions, the corresponding differences are about 7.4 calls saved and .86 fewer correct answers.

\clearpage
\section{Price Sensitivity and Failures Between Grid Points}
\outlineentry{1}{\thesection. Price Sensitivity and Failures Between Grid Points}
\label{app:price}

\begin{figure}[!ht]
\centering
\includegraphics[width=\linewidth]{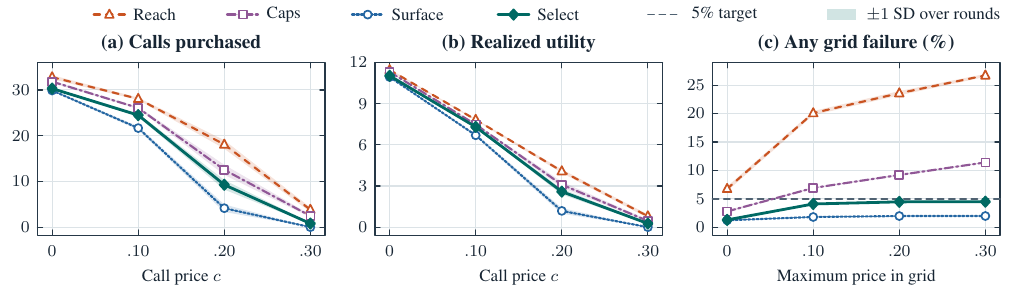}
\caption{\textbf{Prices affect both spending and exposure to failure.} Panels (a) and (b) use the largest cap. Panel (c) checks for failure at any cap and displayed price up to that point. Shading covers one sample standard deviation across the five round means.}
\label{fig:trade}
\end{figure}

\noindent \textbf{Changing the price after calibration.}
A service committed to $c=.10$ but free to choose its cap can use Caps. At this price Reach fails on 2.00\% of deployments at the largest cap, yet in 17.20\% at least one cap fails. Caps reduces the latter to 5.00\% after rounding, giving up .35 units of utility at the largest cap. As the operator adds prices, the set of batches with a failing option can only grow. Panel (c) includes zero in the set of available prices at every point along the curve.

\noindent \textbf{Why the four-price grid can miss failures.}
By Lemma~\ref{thm:score} and Proposition~\ref{thm:select}, the same score exceedance identifies failures of both policies over the full price continuum. Each of the 22,500 groups of twenty rotations has one unique positive maximum score. Only holding out that maximum yields a strict exceedance. Table~\ref{tab:pricecounts} therefore reports a failure rate of exactly 5\% for both policies. A Surface failure transfers to Select at the same price by reducing the cap to the winning length. Conversely, the price that reveals a corresponding failure of Surface can fall strictly between two points on the grid.

\begin{table}[!ht]
\centering
\caption{\textbf{Failures visible on the four-price grid.} We count deployments with at least one failing choice among 450,000 trials using Relative. Both searches include every cap. The grid uses $c\in\{0,.10,.20,.30\}$, whereas the exact test covers $c\ge0$.}
\label{tab:pricecounts}
\begin{tabular*}{\linewidth}{@{\extracolsep{\fill}}lrrrrr@{}}
\toprule
Policy & On grid & Grid rate & Missed by grid & All prices & All-price rate \\
\midrule
Surface & 8,854 & 1.97\% & 13,646 & 22,500 & 5.00\% \\
\ours{Select} & 20,175 & 4.48\% & 2,325 & 22,500 & 5.00\% \\
\bottomrule
\end{tabular*}
\end{table}

\noindent \textbf{A price the grid misses.}
Consider a batch with $K=2$, $w=(0,1,2)$, $V=(0,.25,.30)$, $G=(0,0,-1)$, no flags and $\widehat\lambda=.20$. Surface has $W=(0,.05,-.10)$. At zero price it chooses one call at either positive cap and breaks even. At prices $.10,.20,.30$ it buys nothing. Its only positive anchor is one, with $L_1=J_1=1$ and hence $L_2=J_2=0$. At zero price Select admits both lengths and chooses two at cap two, losing one answer. At $.10$ and $.20$ Select buys one call and fails to cover its cost. At $.30$ it buys nothing. Thus the grid detects a failure for Select alone. At the omitted price $.025$ and cap one, both policies buy one call and fail to cover its cost. The full set of settings therefore exposes a failure for each rule.

\noindent \textbf{Variation across rounds.}
Across offsets 101--105, the grid failure percentages for Select are 4.48, 4.46, 4.49, 4.46 and 4.53. Its mean gains at zero price range from 10.99 to 11.06. At $.20$ the mean number of purchases ranges from 8.19 to 10.50 and mean utility from 2.34 to 2.86. This variation can obscure small differences between rankings at one price.

\noindent \textbf{Bound violations versus decision failures.}
At zero price and the largest cap, Select realizes less than its reported gain bound on 1.36\% of deployments. Only .52\% fail one of the two decision tests. For instance, an outcome of one when the bound was two misses the bound but may still match the fallback and pay for the calls. The reported failure rates therefore distinguish missing a numerical gain bound from failing to cover the cost or match the flagged fallback.

\end{document}